\pdfoutput=1
\documentclass[11pt, logo, onecolumn, copyright, colorlinks=true, allcolors=blue]{nvidiatechreport}

\usepackage{amsmath,amsfonts,bm}

\def\eqref#1{equation~\ref{#1}}

\def\1{\bm{1}}

\def\re{{\textnormal{e}}}

\DeclareMathAlphabet{\mathsfit}{\encodingdefault}{\sfdefault}{m}{sl}
\SetMathAlphabet{\mathsfit}{bold}{\encodingdefault}{\sfdefault}{bx}{n}

\newcommand{\KL}{D_{\mathrm{KL}}}

\usepackage{url}
\usepackage{hyperref}
\usepackage{graphicx}
\usepackage{subcaption,ragged2e}
\usepackage[round]{natbib}
\usepackage{placeins}
\usepackage{todonotes}

\usepackage[normalem]{ulem}
\usepackage[utf8]{inputenc}
\usepackage[T1]{fontenc}
\usepackage{tikz}
\usepackage{pgf-pie}
\usepackage{enumitem}
\usetikzlibrary{positioning}
\usetikzlibrary{calc}
\usetikzlibrary{arrows.meta,calc}
\pgfdeclarelayer{dorypanels}
\pgfsetlayers{dorypanels,main}

\definecolor{doryInk}{HTML}{233247}
\definecolor{dorySlate}{HTML}{8296B3}
\definecolor{doryPeach}{HTML}{C98F69}
\definecolor{doryHin}{HTML}{3D6FBF}   
\definecolor{doryCond}{HTML}{8A62B8}  
\definecolor{doryGate}{HTML}{5A9A1C}  
\definecolor{doryGDP}{HTML}{3A9A8C}   
\definecolor{doryAttn}{HTML}{C0607E}  
\definecolor{doryMLP}{HTML}{D2A03C}   
\colorlet{doryLayerg}{doryGDP}
\colorlet{doryLayera}{doryAttn}
\colorlet{doryLayerf}{doryMLP}

\tikzset{
  dory/.style={x=1cm, y=1cm, >={Triangle[length=1.6mm,width=1.3mm]},
    font=\sffamily\fontsize{8}{9.6}\selectfont, text=doryInk},
  dory panel/.style={draw=doryInk!18, fill=doryInk!2.5, rounded corners=4pt, line width=.5pt},
  dory title/.style={anchor=north west, inner ysep=0pt, inner xsep=0pt,
    font=\sffamily\bfseries\fontsize{9}{10.8}\selectfont},
  dory sub/.style={anchor=north west, inner sep=0pt, align=left,
    font=\sffamily\fontsize{7}{8.4}\selectfont, text=doryInk!78},
  dory small/.style={font=\sffamily\fontsize{7}{8.4}\selectfont},
  dory io/.style={font=\sffamily\fontsize{7}{8.4}\selectfont, text height=1.7ex, text depth=.4ex},
  dory box/.style={draw=dorySlate!80!black, fill=dorySlate!16, rounded corners=2.5pt,
    line width=.55pt, align=center, inner sep=2.2pt},
  dory tok/.style={dory box, draw=doryPeach!80!black, fill=doryPeach!20},
  dory rec/.style={dory box, draw=dorySlate!95!black, fill=dorySlate!34},
  dory cond/.style={dory box, draw=doryCond!85!black, fill=doryCond!12},
  dory gatebox/.style={dory box, draw=doryGate!85!black, fill=doryGate!12},
  dory gdpbox/.style={dory box, draw=doryGDP!85!black, fill=doryGDP!14},
  dory attnbox/.style={dory box, draw=doryAttn!85!black, fill=doryAttn!12},
  dory mlpbox/.style={dory box, draw=doryMLP!85!black, fill=doryMLP!18},
  dory flow/.style={->, line width=.7pt, draw=doryInk},
  dory hinflow/.style={->, line width=.8pt, draw=doryHin},
  dory condflow/.style={->, line width=.7pt, draw=doryCond},
  dory gateflow/.style={->, line width=.75pt, draw=doryGate!90!black},
  dory sum/.style={circle, draw=doryInk, fill=white, line width=.55pt, inner sep=0pt,
    minimum size=4mm},
  dory badge/.style={rounded corners=2pt, fill=doryCond!88!black, text=white, inner sep=1.3pt,
    font=\sffamily\fontsize{7}{8}\selectfont},
  dory dot/.style={circle, fill=#1, inner sep=0pt, minimum size=3pt},
}

\newcommand{\doryanchory}[3]{\pgfpointanchor{#1}{#2}\pgfgetlastxy{\doryanchorx}{#3}}

\newcommand{\dorypad}{0.15cm}
\newcommand{\doryframe}[3]{%
  \doryanchory{#1}{north}{\dorybbn}\doryanchory{#1}{south}{\dorybbs}%
  \begin{pgfonlayer}{dorypanels}%
    \draw[dory panel] ({#2},{\dorybbs-\dorypad}) rectangle ({#3},{\dorybbn+\dorypad});%
  \end{pgfonlayer}%
  \pgfresetboundingbox
  \path[use as bounding box] ({#2},{\dorybbs-\dorypad}) rectangle ({#3},{\dorybbn+\dorypad});}

\newcommand{\doryLin}{8.25}
\newcommand{\doryLtop}{7.55}
\newcommand{\doryLcore}{4.23}
\newcommand{\doryLnorm}{2.85}
\newcommand{\doryLout}{1.9}
\newcommand{\doryLend}{1.3}
\newcommand{\doryLlab}{1.36}
\newcommand{\doryhin}{h^{\mathrm{in}}}
\newcommand{\dorycondc}[1]{\textcolor{doryCond!85!black}{$#1$}}
\newcommand{\dorygdpw}{\textcolor{doryGDP!75!black}{GDP}}
\newcommand{\doryattnw}{\textcolor{doryAttn!85!black}{attention}}
\newcommand{\dorymlpw}{\textcolor{doryMLP!70!black}{MLP}}
\usepackage{pgfplots}
\pgfplotsset{compat=1.18}

\colorlet{ptK1}{doryHin!18}
\colorlet{ptK2}{doryHin!42}
\colorlet{ptK3}{doryHin!70}
\colorlet{ptK4}{doryHin!80!black}
\colorlet{ptBefore}{doryInk!42}
\colorlet{ptAfter}{doryGate}
\colorlet{ptStart}{doryInk!42}
\colorlet{ptSingle}{doryPeach}
\colorlet{ptStatic}{doryCond}
\colorlet{ptDynamic}{doryGate}
\colorlet{ptMath}{doryHin}
\colorlet{ptScience}{doryGDP}
\colorlet{ptCode}{doryMLP}
\colorlet{ptTool}{doryAttn}
\colorlet{ptFrozen}{doryInk!14}

\tikzset{
  pt stage/.style={draw=doryInk!25, fill=doryInk!2.5, rounded corners=4pt, line width=.55pt},
  pt end/.style={dory box, minimum height=1.3cm, text width=1.6cm},
  pt tag/.style={rounded corners=2pt, draw=doryInk!30, fill=white, inner sep=2.2pt,
    font=\sffamily\fontsize{7}{8.4}\selectfont, text=doryInk},
  pt bar/.style={draw=doryInk!55, line width=.35pt},
  pt student/.style={dory rec, minimum width=1.3cm, minimum height=.5cm},
  pt idle/.style={draw=doryInk!22, dash pattern=on 1.5pt off 1.2pt, fill=white, text=doryInk!38,
    rounded corners=2.5pt, line width=.5pt, minimum width=1.3cm, minimum height=.5cm, inner sep=2.2pt},
  pt frozen/.style={dory box, draw=doryInk!55, fill=ptFrozen, minimum width=1.8cm, minimum height=.5cm},
  pt moving/.style={dory rec, dash pattern=on 2.4pt off 1.3pt, minimum width=1.8cm, minimum height=.5cm},
  pt score/.style={->, line width=.75pt, draw=doryGate!85!black},
}

\pgfplotsset{
  pt axis/.style={
    font=\sffamily\fontsize{8}{9.6}\selectfont,
    ticklabel style={font=\sffamily\fontsize{7.5}{9}\selectfont, text=doryInk!75},
    label style={font=\sffamily\fontsize{8}{9.6}\selectfont, text=doryInk!85},
    axis line style={doryInk!45}, tick style={doryInk!45}, major tick length=0pt,
    axis x line*=bottom, axis y line*=left,
    ymajorgrids=true, major grid style={draw=doryInk, line width=.4pt, opacity=.1},
    legend style={draw=none, fill=none, font=\sffamily\fontsize{7.5}{9}\selectfont,
      legend cell align=left},
    /pgf/number format/assume math mode=true,
    every axis plot/.append style={line width=1.3pt, mark size=2.2pt},
  },
}

\newcommand{\ptrowy}[1]{\fpeval{0.72*(#1-1)}}
\newcommand{\ptladderframe}{%
  \node[dory small, font=\sffamily\bfseries\fontsize{7.5}{9}\selectfont] at (0.95,2.75) {Student};
  \node[dory small, font=\sffamily\bfseries\fontsize{7.5}{9}\selectfont] at (3.75,2.75) {Teacher};
  \foreach \k in {1,...,4}
    \node[pt idle] (s\k) at (0.95,{\ptrowy{\k}}) {$k=\k$};
}
\newcommand{\ptstudent}[2]{%
  \node[pt student] (s#1) at (0.95,{\ptrowy{#1}}) {$k=#1$};
  \node[anchor=east, dory small, text=doryInk!70] at (0.2,{\ptrowy{#1}}) {#2};
}
\newcommand{\ptteacher}[3]{%
  \node[pt #2] (t#1) at (3.75,{\ptrowy{#1}})
    {$k'=#1$, \ifx\relax#2\relax\else\csname ptw#2\endcsname\fi};
  \draw[pt score] (s#3.east) -- (t#1.west);
}

\usepackage{array}
\usepackage{booktabs}
\usepackage{wrapfig}
\usepackage{caption}
\usepackage{listings}
\usepackage{adjustbox}
\usepackage{footnote}
\usepackage{multirow}
\usepackage{amsmath}
\usepackage{amsfonts}
\usepackage{breakcites}
\usepackage{blindtext}
\usepackage{svg}
\usepackage[most]{tcolorbox}
\usepackage{tabularx}
\usepackage{graphicx}
\usepackage{xcolor}
\usepackage{float}
\usepackage{needspace}
\usepackage{makecell}
\usepackage{colortbl}
\usepackage{stfloats}
\setlist[itemize]{topsep=1pt,itemsep=1pt}
\setlist[enumerate]{topsep=1pt,itemsep=1pt}
\usepackage{xparse}
\RenewDocumentCommand{\paragraph}{s o m}{%
  \par\medskip\noindent\textbf{#3}\quad\ignorespaces
}

\definecolor{pastelblue}{RGB}{173,216,230}
\definecolor{pastelyellow}{RGB}{255,253,208}
\definecolor{pastelpink}{RGB}{255,209,220}
\definecolor{pastelgreen}{RGB}{176,226,172}
\definecolor{pastellavender}{RGB}{230,230,250}
\definecolor{NvidiaGreen}{RGB}{118, 185, 0}

\newcommand{\ourmodel}{Dory2.0\xspace}
\newcommand{\ourbasemodel}{Dory2.0 Base\xspace}

\title{Dory2.0 4B: A Looped Language Model That Teaches Itself}

\renewcommand{\Affilfont}{\normalfont\normalsize}
\author{Faisal Ladhak\textsuperscript{*}, Shantanu Acharya\textsuperscript{*}, Adi Renduchintala, Brian Chmiel, Santiago Akle Serano, Simeng Sun, Krishna C Puvvada, Boris Ginsburg}
\affil{\texttt{\{fladhak,shantanua\}@nvidia.com}}
\date{}
\newcommand{\equalcontributiontext}{\footerfont\textsuperscript{*}Equal contribution.}

\hypersetup{
  pdftitle={Dory2.0 4B: A Looped Language Model That Teaches Itself},
  pdfauthor={Faisal Ladhak, Shantanu Acharya, Adi Renduchintala, Brian Chmiel, Santiago Akle Serano, Simeng Sun, Krishna C Puvvada, Boris Ginsburg},
}

\begin{document}

\begin{abstract}
\large \textbf{Abstract}

\normalsize
We present \ourmodel, a 4B-parameter looped language model whose accuracy improves with the number of loops per token. \ourmodel is a hybrid model that combines Gated DeltaProduct and attention layers and applies a shared recurrent block one to four times, allowing a single checkpoint to serve multiple inference compute budgets without adding parameters. Its looping mechanism includes an adaptive-delta update that learns how far each token's hidden state moves in each loop, and loop conditioning that tells the recurrent block its position within the requested loop count. We also introduce depth distillation, a post-training stage in which the model at more loops serves as a teacher for itself at fewer loops, improving the average score at every loop count, with the largest gain at one loop. Across 13 benchmarks, increasing the loop count from one to four raises \ourmodel{}'s average score from 43.3 to 58.6, on par with a model that has almost $9\times$ as many total parameters, while reducing output length by 44\%. To improve inference efficiency, we apply last-loop KV caching, which keeps attention KV memory at its one-loop size, and self-speculative decoding, which achieves up to $1.78\times$ the decode throughput of standard four-loop decoding using the same checkpoint. We release \ourmodel weights in BF16, NVFP4, and GGUF formats.
\end{abstract}

\maketitle

\section{Introduction}
\label{sec:introduction}

Test-time compute is usually scaled through longer reasoning traces, whose latency and KV-cache memory grow with every generated token. Looped (latent-recurrent) language models offer a complementary approach. By repeatedly applying a shared block of layers, they increase the computation per token in latent space without adding parameters~\citep{dehghani2019universal,saunshi2025reasoning,geiping2025scaling,zhu2025ouro}. We present \ourmodel, a 4B-parameter looped hybrid language model that applies its shared recurrent block one to four times per token, with the loop count set per request, so a single checkpoint serves multiple inference compute budgets. Because accuracy improves with loop count, variable looping also creates an opportunity during post-training. The model at more loops can serve as a teacher for itself at fewer loops, an approach we call depth distillation.

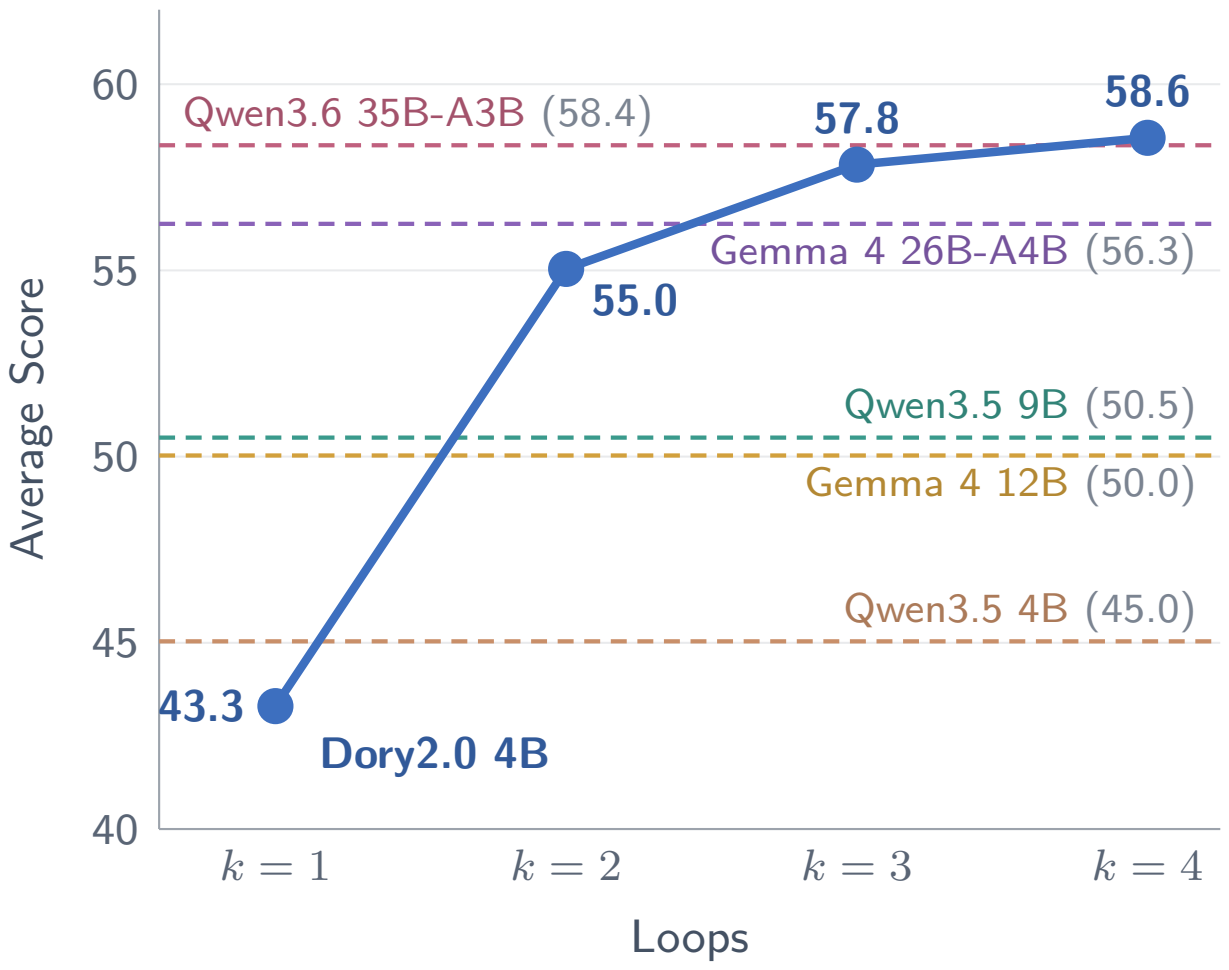
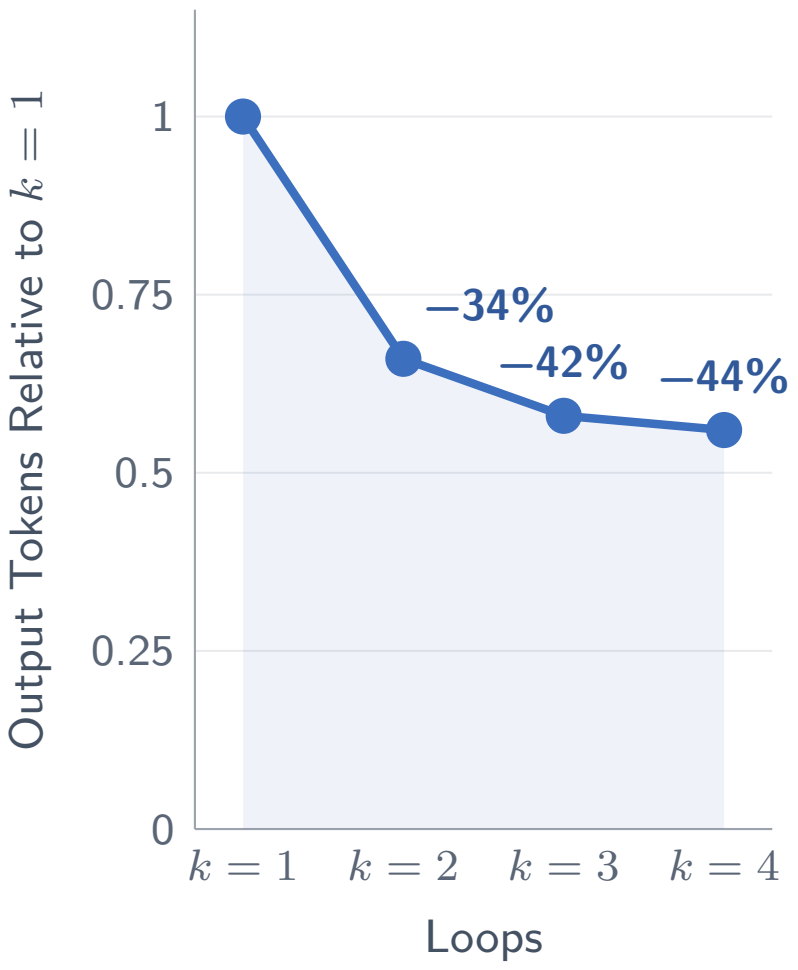
\begin{figure}[t]
  \centering
  \captionsetup[subfigure]{labelsep=space}
  \begin{subfigure}[b]{0.6\linewidth}
    \centering
\begin{tikzpicture}
\begin{axis}[pt axis, ticklabel style={font=\sffamily\fontsize{8.3}{10}\selectfont}, label style={font=\sffamily\fontsize{8.8}{10.6}\selectfont}, width=8.6cm, height=7.0cm, clip=false,
  xmin=0.6, xmax=4.25, ymin=40, ymax=62, xtick={1,2,3,4}, ytick={40,45,50,55,60},
  xticklabels={$k=1$,$k=2$,$k=3$,$k=4$},
  xlabel={Loops}, ylabel={Average Score}]
\newcommand{\ptbaseline}[6]{%
  \addplot[#2, line width=.8pt, dash pattern=on 3pt off 2pt, forget plot] coordinates {(0.6,#1) (4.25,#1)};
  \node[anchor=#4, text=#2!85!black, font=\sffamily\fontsize{7.8}{9.4}\selectfont, inner sep=1.5pt]
    at (axis cs:#3,#1) {#5 \textcolor{doryInk!60}{(#6)}};}
\ptbaseline{58.36}{doryAttn}{0.65}{south west}{Qwen3.6 35B-A3B}{58.4}
\ptbaseline{56.25}{doryCond}{4.2}{north east}{Gemma 4 26B-A4B}{56.3}
\ptbaseline{50.51}{doryGDP}{4.2}{south east}{Qwen3.5 9B}{50.5}
\ptbaseline{50.03}{doryMLP}{4.2}{north east}{Gemma 4 12B}{50.0}
\ptbaseline{45.04}{doryPeach}{4.2}{south east}{Qwen3.5 4B}{45.0}
\addplot[doryHin, line width=1.6pt, mark=*, mark size=2.6pt, nodes near coords,
  nodes near coords style={anchor=south, yshift=1.5pt,
    font=\sffamily\bfseries\fontsize{8.3}{10}\selectfont, text=doryHin!80!black},
  point meta=explicit symbolic]
  coordinates {(1,43.30) [] (2,55.04) [] (3,57.84) [57.8] (4,58.56) [58.6]};
\node[anchor=east, xshift=-2pt, text=doryHin!80!black, font=\sffamily\bfseries\fontsize{8.3}{10}\selectfont]
  at (axis cs:1,43.30) {43.3};
\node[anchor=north west, xshift=1pt, yshift=1pt, text=doryHin!80!black, font=\sffamily\bfseries\fontsize{8.3}{10}\selectfont]
  at (axis cs:2,55.04) {55.0};
\node[anchor=north west, text=doryHin!80!black, font=\sffamily\bfseries\fontsize{8.3}{10}\selectfont]
  at (axis cs:1.08,43.0) {Dory2.0 4B};
\end{axis}
\end{tikzpicture}
    \caption{Average Benchmark Score}
    \label{fig:avg_score}
  \end{subfigure}\hfill
  \begin{subfigure}[b]{0.38\linewidth}
    \centering
\begin{tikzpicture}
\begin{axis}[pt axis, ticklabel style={font=\sffamily\fontsize{8.3}{10}\selectfont}, label style={font=\sffamily\fontsize{8.8}{10.6}\selectfont}, width=5.4cm, height=7.0cm, clip=false,
  xmin=0.7, xmax=4.3, ymin=0, ymax=1.15, xtick={1,2,3,4}, ytick={0,0.25,0.5,0.75,1},
  xticklabels={$k=1$,$k=2$,$k=3$,$k=4$},
  yticklabel style={/pgf/number format/fixed, /pgf/number format/precision=2},
  xlabel={Loops}, ylabel={Output Tokens Relative to $k=1$}]
\addplot[draw=none, fill=doryHin, fill opacity=.08, forget plot] coordinates {(1,1.00) (2,0.66) (3,0.58) (4,0.56)} \closedcycle;
\addplot[doryHin, line width=1.6pt, mark=*, mark size=2.6pt] coordinates {(1,1.00) (2,0.66) (3,0.58) (4,0.56)};
\node[anchor=south west, yshift=3pt, font=\sffamily\bfseries\fontsize{8.3}{10}\selectfont, text=doryHin!80!black] at (axis cs:2,0.66) {\textminus34\%};
\node[anchor=south, yshift=3pt, font=\sffamily\bfseries\fontsize{8.3}{10}\selectfont, text=doryHin!80!black] at (axis cs:3,0.58) {\textminus42\%};
\node[anchor=south, yshift=3pt, font=\sffamily\bfseries\fontsize{8.3}{10}\selectfont, text=doryHin!80!black] at (axis cs:4,0.56) {\textminus44\%};
\end{axis}
\end{tikzpicture}
    \caption{Output Tokens Relative to One Loop}
    \label{fig:output_tokens}
  \end{subfigure}
  \caption{Accuracy and output length of \ourmodel at loop counts $k=1,\ldots,4$. (a)~Average score over the 13 benchmarks of Table~\ref{tab:pt_main_results}. Benchmarks are weighted equally, with GDPval-AA v2 normalized as $(\mathrm{Elo}-500)/20$. Dashed lines mark the average score of each baseline. (b)~Output tokens relative to $k=1$, as a geometric mean over the 13 benchmarks. Labels show percentage reductions relative to one loop.}
  \label{fig:benchmark_avg}
\end{figure}

Across 13 benchmarks spanning agentic tasks, coding, math, knowledge, instruction following, and long context (Table~\ref{tab:pt_main_results}), the average score of \ourmodel improves from 43.3 at one loop to 55.0, 57.8, and 58.6 at two, three, and four loops, respectively (Figure~\ref{fig:avg_score}). All benchmarks improve from one to four loops, with the largest gains coming from the second loop. At one loop, \ourmodel is slightly below Qwen3.5 4B (43.3 versus 45.0), and at four loops it competes with Qwen3.6 35B-A3B (58.6 versus 58.4), a model with roughly $9\times$ as many total parameters. Relative to one loop, \ourmodel generates 34\% fewer output tokens at two loops and 44\% fewer at four (Figure~\ref{fig:output_tokens}). Shorter outputs and higher solve rates can offset the added compute per token, and at two loops the estimated cost per solved task is lower than at one loop on 10 of the 13 benchmarks (Section~\ref{sec:post_training_token_efficiency}).

\ourmodel adopts the looped architecture of \citet{ladhak2026elr} and differs from its predecessor, Dory1.0~\citep{fishman2026dory}, in three ways (Section~\ref{sec:architecture}). First, it replaces the normalized Transformer backbone of Dory1.0 with a hybrid of Gated DeltaProduct (GDP)~\citep{siems2025deltaproduct} and attention layers. Only three of the 24 layers in the recurrent block use attention, and the rest are GDP and MLP layers, whose per-token cost does not grow with context length. Going from one to four loops increases the effective depth from 52 to 124 layers without adding parameters. Second, instead of taking each loop's normalized output as the next state, an adaptive-delta update learns, for each token and channel, how far to move the state toward the recurrent-block output. Third, loop conditioning provides the recurrent and output blocks with explicit information about the requested loop count and the model's progress through it.

We pretrain \ourmodel on 7T tokens of the Nemotron~3 Ultra pretraining data~\citep{nvidia2026nemotron3ultra} with the delayed mixed-depth schedule of \citet{ladhak2026elr} (Section~\ref{sec:pretraining}). The first half of pretraining runs at one loop, and the second half mixes one to four loops. Unlike Dory1.0, which truncated backpropagation through loops, \ourmodel backpropagates through all executed loops. Delaying looping limits the estimated increase in layer executions to 31\% relative to training at one loop throughout. A further 50B tokens extend the context length from 8K to 256K tokens. Post-training follows the supervised fine-tuning (SFT) and reinforcement learning with verifiable rewards (RLVR) recipe of Dory1.0, including its difficulty-aware loop curriculum, which preferentially routes harder prompts to higher loop counts (Section~\ref{sec:post_training}).

In the final stage of post-training, we introduce depth distillation (Section~\ref{sec:post_training_depth_distillation}), a form of on-policy distillation~\citep{agarwal2024onpolicy,lu2025onpolicydistillation} in which the model learns at lower loop counts from its own predictions at higher loop counts, eliminating the need for an external teacher. We train a depth ladder in which the student at $k\in\{1,2,3\}$ loops learns from the same model at $k+1$ loops. Using only math and code prompts, depth distillation improves the 13-benchmark average at every loop count, with the largest gain at one loop (from 38.5 to 43.3).

To reduce the memory and latency overhead of looping, we independently evaluate two inference optimizations (Section~\ref{sec:inference_optimization}). Last-loop KV caching~\citep{ladhak2026elr,fishman2026dory} keeps a single cache per recurrent attention layer, holding attention KV memory at its one-loop size for any loop count without retraining, while retaining about 90\% of the average gain from one to four loops. Self-speculative decoding uses the same checkpoint to draft at one loop and verify at four loops, reaching up to $1.78\times$ the decode throughput of four-loop decoding without speculation.

\needspace{5\baselineskip}
We release \ourmodel model weights in the following formats:
\begin{itemize}
  \item BF16: \href{https://huggingface.co/nvidia/NVIDIA-Nemotron-Labs-Dory2.0-4B-BF16}{NVIDIA-Nemotron-Labs-Dory2.0-4B-BF16~\raisebox{-0.15em}{\includegraphics[height=1em]{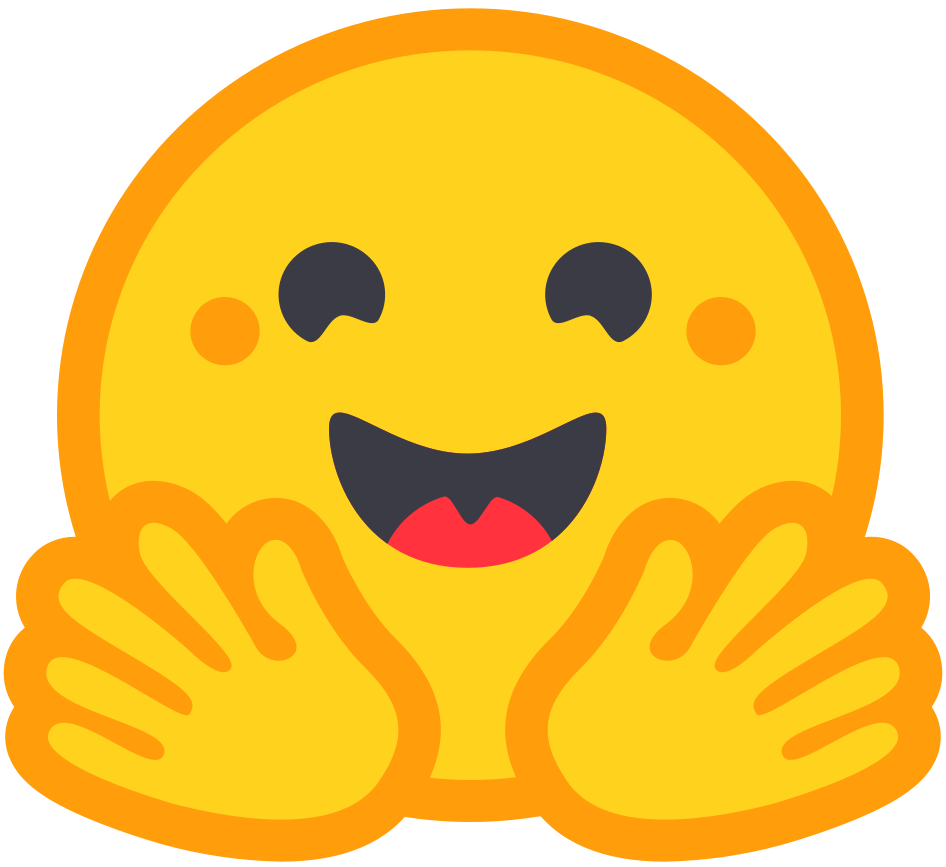}}}.
  \item NVFP4: \href{https://huggingface.co/nvidia/NVIDIA-Nemotron-Labs-Dory2.0-4B-NVFP4}{NVIDIA-Nemotron-Labs-Dory2.0-4B-NVFP4~\raisebox{-0.15em}{\includegraphics[height=1em]{assets/huggingface-color.png}}}.
  \item GGUF (BF16): \href{https://huggingface.co/nvidia/NVIDIA-Nemotron-Labs-Dory2.0-4B-GGUF}{NVIDIA-Nemotron-Labs-Dory2.0-4B-GGUF~\raisebox{-0.15em}{\includegraphics[height=1em]{assets/huggingface-color.png}}}.
  \item GGUF (NVFP4): \href{https://huggingface.co/nvidia/NVIDIA-Nemotron-Labs-Dory2.0-4B-NVFP4-GGUF}{NVIDIA-Nemotron-Labs-Dory2.0-4B-NVFP4-GGUF~\raisebox{-0.15em}{\includegraphics[height=1em]{assets/huggingface-color.png}}}.
\end{itemize}

In the following sections, we describe the model architecture (Section~\ref{sec:architecture}), the pretraining recipe (Section~\ref{sec:pretraining}), post-training and evaluation (Section~\ref{sec:post_training}), and inference optimizations (Section~\ref{sec:inference_optimization}).

\section{Model Architecture}
\label{sec:architecture}

\begin{figure}[!t]
  \centering
  \captionsetup[subfigure]{labelsep=space}
  \begin{subfigure}{\linewidth}
    \centering
\begin{tikzpicture}[dory]
\begin{scope}[local bounding box=bb]
\draw[dory hinflow,-] (8.6,4.62) -- ++(.45,0);
\node[anchor=west, dory small, inner sep=0pt] at (9.15,4.62) {$\doryhin$: output of the input block};
\node[dory badge] at (13.45,4.62) {$c_i$};
\node[anchor=west, dory small, inner sep=0pt] at (13.72,4.62) {Loop conditioning};

\def\ym{3.0}
\node[dory tok, minimum width=1.4cm, minimum height=.95cm] (emb) at (1.0,\ym) {Token\\Embedding};
\node[dory box, minimum width=2.0cm, minimum height=.95cm] (inb) at (3.13,\ym)
  {\textbf{Input Block} $\mathcal{I}$\\14 layers};
\draw[dory flow] (emb) -- (inb);
\node[dory small, text=doryInk!60, anchor=north] at ([yshift=-2pt]inb.south) {\itshape Not conditioned};

\draw[draw=dorySlate!75, fill=dorySlate!8, rounded corners=4pt, line width=.55pt,
  dash pattern=on 3pt off 1.6pt] (5.31,1.95) rectangle (12.52,3.62);
\node[dory rec, minimum width=1.5cm, minimum height=.85cm] (l1) at (6.26,\ym) {\textbf{Loop 1}\\$\mathcal{R}_\theta$};
\node[dory rec, minimum width=1.5cm, minimum height=.85cm] (l2) at (8.35,\ym) {\textbf{Loop 2}\\$\mathcal{R}_\theta$};
\node (dots) at (9.82,\ym) {$\cdots$};
\node[dory rec, minimum width=1.5cm, minimum height=.85cm] (lk) at (11.57,\ym) {\textbf{Loop $k$}\\$\mathcal{R}_\theta$};
\draw[dory flow] (l1) -- node[above]{$s_1$} (l2);
\draw[dory flow] (l2) -- node[above]{$s_2$} (dots);
\draw[dory flow] (dots) -- node[above]{$s_{k-1}$} (lk);
\node[dory small, text=doryInk!85] at (8.92,2.17)
  {Shared Block $\mathcal{R}_\theta$ (24 layers), same weights on every loop};

\node[dory box, minimum width=2.1cm, minimum height=.95cm] (outb) at (14.04,\ym)
  {\textbf{Output Block} $\mathcal{O}$\\14 layers};
\node[dory tok, minimum width=.9cm, minimum height=.95cm] (head) at (15.89,\ym) {LM\\Head};

\draw[dory flow] (inb) -- (l1);
\node[dory small, anchor=north] at (4.72,\ym-.04) {$s_0=\doryhin$};
\draw[dory flow] (lk) -- node[above]{$s_k$} (outb);
\draw[dory flow] (outb) -- (head);

\def\yh{3.9}
\coordinate (tap) at (4.46,\ym);
\draw[dory hinflow,-] (tap) -- (tap |- 0,\yh) -- (lk.north |- 0,\yh);
\foreach \n in {l1,l2,lk} \draw[dory hinflow] (\n.north |- 0,\yh) -- (\n.north);
\node[dory dot=doryHin] at (tap) {};
\node[anchor=south, dory small, text=doryHin!80!black] at (8.87,\yh)
  {$\doryhin$ is added to the state at the start of every loop};

\foreach \n/\c in {l1/c_1, l2/c_2, lk/c_k, outb/c_k} \node[dory badge] at (\n.south) {$\c$};

\node[draw=dorySlate!45, fill=dorySlate!10, rounded corners=3pt, inner xsep=5pt, inner ysep=2.5pt]
  at (8.3,1.45) {\textbf{52 unique layers}\quad$\cdot$\quad Each extra loop adds 24 layer visits per token.};
\end{scope}
\doryframe{bb}{0cm}{16.6cm}
\end{tikzpicture}%
    \caption{Overview}
    \label{fig:dory2_overview}
  \end{subfigure}

  \medskip
  \begin{subfigure}{\linewidth}
    \centering
\begin{tikzpicture}[dory]
\begin{scope}[local bounding box=bb]
\def\yb{8.55}  
\def\yg{9.8}   
\def\ys{10.3}  
\def\yc{7.0}   

\node[dory sum] (plus) at (1.42,\yb) {$+$};
\draw[dory flow] (.3,\yb) -- (plus);
\node[anchor=south] at (.6,\yb) {$s_{i-1}$};
\coordinate (split) at (.9,\yb);
\node[text=doryHin!80!black] (hinlab) at (1.42,9.5) {$\doryhin$};
\draw[dory hinflow] (hinlab) -- (plus);
\coordinate (st) at (2.02,\yb);

\node[dory cond, minimum width=2.6cm, minimum height=1.45cm] (entry) at (3.75,\yb)
  {\textbf{Entry Modulation}\\Normalize and\\re-inject $\doryhin$\\[1pt]
   {\fontsize{7}{8.4}\selectfont From loop 2 onward}};
\draw[dory flow] (plus) -- (entry);
\node[anchor=north] at (st) {$\tilde s_i$};

\node[dory rec, minimum width=3.4cm, minimum height=1.45cm] (R) at (7.55,\yb)
  {\textbf{Shared Block $\mathcal{R}_\theta$}\\24 layers: \dorygdpw, \doryattnw, \dorymlpw\\Every layer conditioned on \dorycondc{c_i}};
\draw[dory flow] (entry) -- node[above]{$z_i$} (R);

\node[dory gatebox, minimum width=3.5cm, minimum height=1.45cm] (upd) at (12.0,\yb)
  {\textbf{Adaptive-Delta Update}\\[2pt]$s_i=s_{i-1}+\hat{\beta}_i\odot(r_i-s_{i-1})$};
\draw[dory flow] (R) -- node[above]{$r_i$} (upd);
\draw[dory flow] (upd.east) -- node[above]{$s_i$} (14.62,\yb);
\node[anchor=west, dory small, align=left] at (14.66,\yb) {Next loop, or\\$\mathcal{O}$ after loop $k$};

\node[dory gatebox, inner sep=2pt] (beta) at (7.55,\yg)
  {$\beta_i=\sigma(W_\beta\tilde s_i+b_\beta)\odot\mathrm{softplus}(\gamma)$};
\draw[dory gateflow,-] (st) -- (st |- beta.west) -- (beta.west);
\draw[dory gateflow] (beta.east) -- (10.77,\yg) -- (10.77,0 |- upd.north);
\node[dory dot=doryGate!90!black] at (st) {};

\draw[dory flow] (split) -- (split |- 0,\ys) -- (13.23,\ys) -- (13.23,0 |- upd.north);
\node[dory dot=doryInk] at (split) {};
\node[dory small, anchor=south] at (6.88,\ys) {$s_{i-1}$};

\node[dory cond, fill=doryCond!20, minimum width=3.2cm] (cnd) at (2.0,\yc)
  {\textbf{Loop Conditioner}\\Loop $i$ of $k$ requested};
\node[dory cond, minimum width=3.5cm] (exit) at (12.0,\yc)
  {\textbf{Exit Gate}\\Scales $\beta_i$ to give $\hat{\beta}_i$};
\draw[dory condflow,-] (cnd.east) -- (exit.west);
\draw[dory condflow] (exit) -- (upd);
\foreach \x in {4.4,7.55} {
  \draw[dory condflow] (\x,\yc) -- (\x,0 |- entry.south);
  \node[dory dot=doryCond] at (\x,\yc) {};
  \node[anchor=west, dory small, text=doryCond!85!black] at (\x+.04,7.45) {$c_i$};
}
\node[dory small, text=doryCond!80!black, anchor=north, inner ysep=0pt] at (6.0,\yc-.12) {Loop progress and budget};
\end{scope}
\doryframe{bb}{0cm}{16.6cm}
\end{tikzpicture}%
    \caption{Inside Loop $i$}
    \label{fig:dory2_loop}
  \end{subfigure}

  \medskip
  \begin{subfigure}{\linewidth}
    \centering
\begin{tikzpicture}[dory]
\begin{scope}[local bounding box=bb]
\foreach \ty/\lab/\x in {g/{GDP $\times$23}/10.75, a/{Attention $\times$6}/12.6, f/{MLP $\times$23}/14.75} {
  \fill[doryLayer\ty!78, draw=doryLayer\ty!80!black, line width=.35pt, rounded corners=.6pt]
    (\x,1.74) rectangle ++(.22,.26);
  \node[anchor=west, dory small] at (\x+.25,1.87) {\lab};
}

\def\cw{.235}\def\pitch{.28}\def\ch{.55}\def\ys{.75}\def\bgap{.22}
\def\xI{.8225}
\pgfmathsetmacro{\xR}{\xI+14*\pitch+\bgap}
\pgfmathsetmacro{\xO}{\xR+24*\pitch+\bgap}
\def\layerrow#1#2{%
  \foreach \ty [count=\j from 0] in {#2} {%
    \fill[doryLayer\ty!78, draw=doryLayer\ty!80!black, line width=.35pt, rounded corners=.6pt]
      ({#1+\j*\pitch},{\ys-\ch/2}) rectangle ++(\cw,\ch);}}
\draw[draw=dorySlate!75, fill=dorySlate!8, rounded corners=3pt, line width=.55pt, dash pattern=on 3pt off 1.6pt]
  ({\xR-.09},{\ys-\ch/2-.09}) rectangle ({\xR+23*\pitch+\cw+.09},{\ys+\ch/2+.09});
\layerrow{\xI}{g,f,g,f,g,a,f,g,f,g,f,g,a,f}
\layerrow{\xR}{g,f,g,f,g,a,f,g,f,g,f,g,a,f,g,f,g,f,g,a,f,g,f,g}
\layerrow{\xO}{f,g,f,g,a,f,g,f,g,f,g,f,g,f}
\node[dory small] at ({\xI+7*\pitch-.0225},1.3) {\textbf{Input} $\mathcal{I}$, 14 layers};
\node[dory small] at ({\xR+12*\pitch-.0225},1.3) {\textbf{Shared} $\mathcal{R}_\theta$, 24 layers, run $k$ times};
\node[dory small] at ({\xO+7*\pitch-.0225},1.3) {\textbf{Output} $\mathcal{O}$, 14 layers};
\end{scope}
\doryframe{bb}{0cm}{16.6cm}
\end{tikzpicture}%
    \caption{Hybrid Layer Layout}
    \label{fig:dory2_layout}
  \end{subfigure}

  \caption{\ourmodel architecture. (a)~A request with loop count $k\in\{1,2,3,4\}$ runs the input block $\mathcal{I}$ and the output block $\mathcal{O}$ once and the shared recurrent block $\mathcal{R}_\theta$ $k$ times with the same weights. The input-block output $h^{\mathrm{in}}$ is added to the state at the start of every loop. Loop $i$ is conditioned on $c_i$, and the output block on $c_k$. (b)~One loop. From the second loop onward, entry modulation renormalizes the state and re-injects $h^{\mathrm{in}}$. The adaptive-delta update moves the state toward the block output $r_i$ with step size $\hat{\beta}_i$, the gate $\beta_i$ scaled by the exit gate. (c)~All 52 layers in order: 23 Gated DeltaProduct (GDP), 6 attention and 23 MLP layers.}
  \label{fig:dory2_model}
\end{figure}
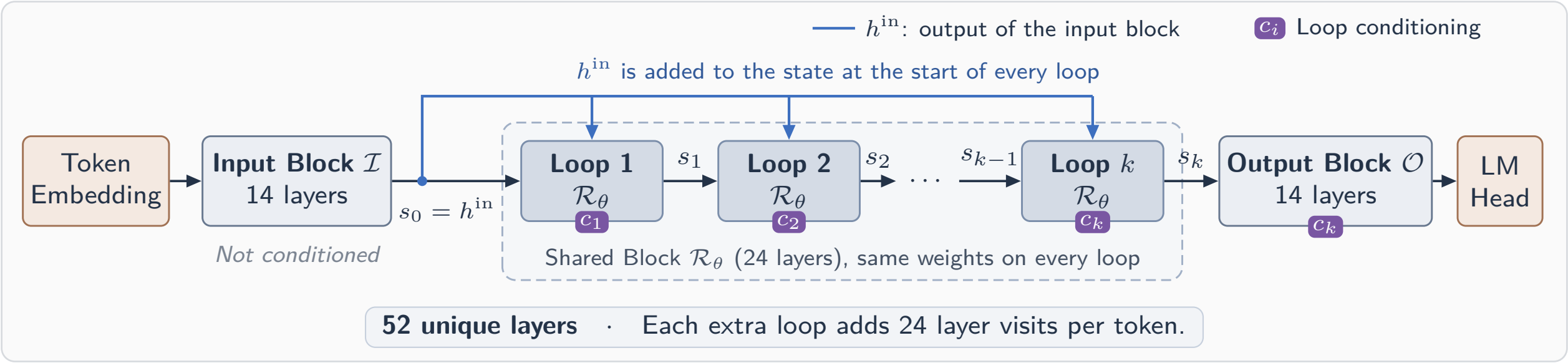
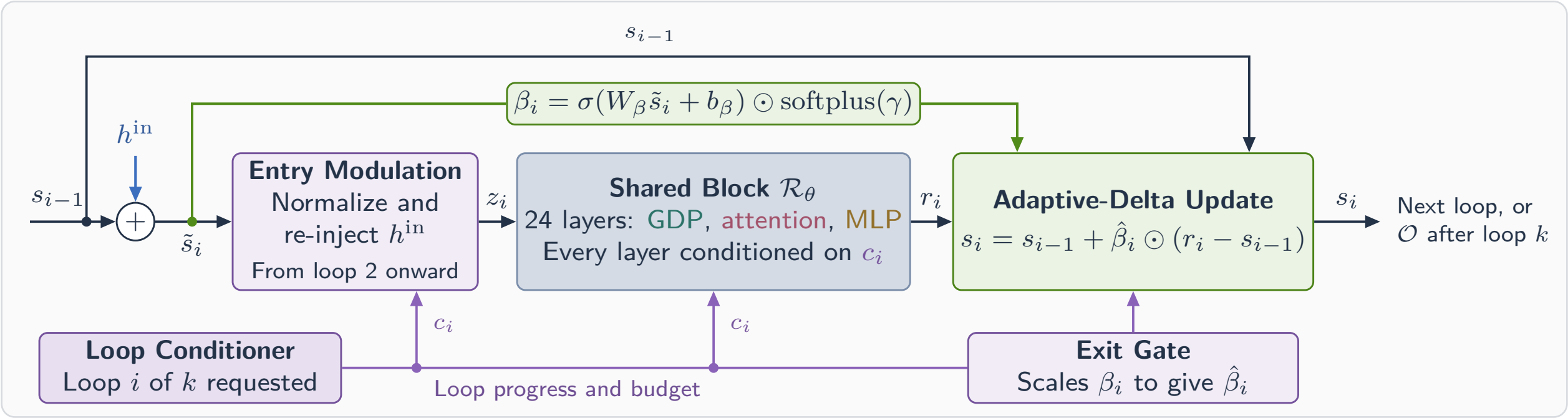
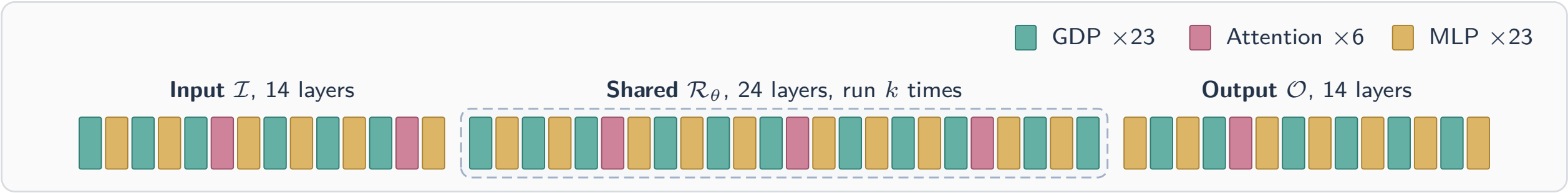

\ourmodel is a 4B-parameter dense hybrid language model whose layers are grouped into an input block, a shared recurrent block, and an output block (Figure~\ref{fig:dory2_model}). It adopts the looped architecture of \citet{ladhak2026elr}. A single checkpoint supports anywhere from one to four loops per request. The input and output blocks each run once, while every additional loop applies the same recurrent-block layers again to refine the hidden state.

\subsection{Overview}
\label{sec:arch_overview}

\ourmodel has 52 layers arranged in three blocks: an input block $\mathcal{I}$ with $L_{\mathrm{in}}=14$ layers, a recurrent block $\mathcal{R}_{\theta}$ with $L_{\mathrm{rec}}=24$ layers and parameters $\theta$, and an output block $\mathcal{O}$ with $L_{\mathrm{out}}=14$ layers (Figure~\ref{fig:dory2_overview}). Given a token sequence $x$, the input block produces a fixed representation $h^{\mathrm{in}} = \mathcal{I}(\operatorname{Emb}(x))$, from which the recurrent state is initialized as $s_0=h^{\mathrm{in}}$ and refined by $k$ applications of the recurrent block (Section~\ref{sec:arch_loop_update}). The output block and language-model head $\mathcal{H}$ then map the final state to logits $o = \mathcal{H}(\mathcal{O}(s_k))$. A forward pass with $k$ loops therefore traverses
\begin{equation}
  D_{\mathrm{eff}}(k) = L_{\mathrm{in}} + k\,L_{\mathrm{rec}} + L_{\mathrm{out}} = 28 + 24k
  \label{eq:dory2_effective_depth}
\end{equation}
layers, from 52 at one loop to 124 at four loops. Each additional loop adds the compute and latency of 24 layers but no parameters.

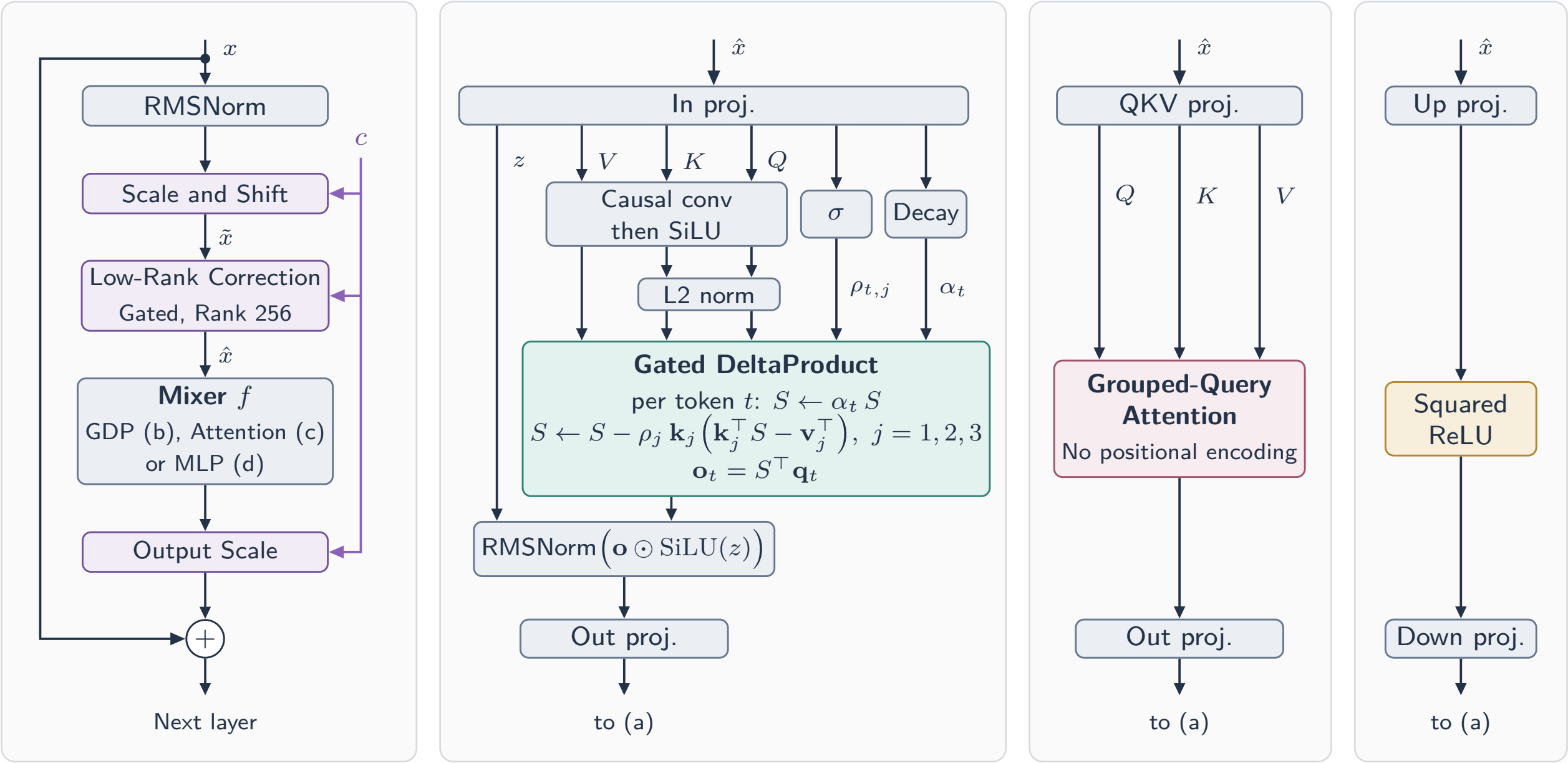
\begin{figure}[htb]
  \centering
  \captionsetup[subfigure]{labelsep=space}
  \begin{subfigure}[t]{4.4cm}
    \centering
\begin{tikzpicture}[dory]
\begin{scope}[local bounding box=bb]
\def\xb{2.3}\def\xs{.55}\def\xc{3.95}\def\ysplit{8.05}
\node[dory box, minimum width=2.6cm, minimum height=.42cm] (n1) at (\xb,\doryLtop) {RMSNorm};
\node[dory cond, minimum width=2.6cm, minimum height=.42cm] (n2) at (\xb,6.620)
  {\fontsize{7.5}{9}\selectfont Scale and Shift};
\node[dory cond, minimum width=2.6cm] (n3) at (\xb,5.536)
  {\fontsize{7.5}{9}\selectfont Low-Rank Correction\\[1pt]{\fontsize{7}{8.4}\selectfont Gated, Rank 256}};
\node[dory box, minimum width=2.6cm] (n4) at (\xb,4.100)
  {\textbf{Mixer $f$}\\[1pt]{\fontsize{7}{8.4}\selectfont GDP (b), Attention (c)}\\{\fontsize{7}{8.4}\selectfont or MLP (d)}};
\node[dory cond, minimum width=2.6cm, minimum height=.42cm] (n5) at (\xb,2.820)
  {\fontsize{7.5}{9}\selectfont Output Scale};
\node[dory sum] (s) at (\xb,\doryLout) {$+$};

\draw[dory flow,-] (\xb,\doryLin) -- (\xb,\ysplit);
\node[anchor=west, dory io] at (\xb+.05,\doryLin-.05) {$x$};
\begin{scope}[>={Triangle[length=1.3mm,width=1.15mm]}]
\draw[dory flow] (\xb,\ysplit) -- (n1);
\draw[dory flow] (n1) -- (n2);
\draw[dory flow] (n2) -- node[right, dory small]{$\tilde x$} (n3);
\draw[dory flow] (n3) -- node[right, dory small]{$\hat x$} (n4);
\draw[dory flow] (n4) -- (n5);
\draw[dory flow] (n5) -- (s);
\draw[dory flow] (s) -- (\xb,\doryLend);
\end{scope}
\draw[dory flow] (\xb,\ysplit) -- (\xs,\ysplit) -- (\xs,\doryLout) -- (s);
\node[dory dot=doryInk] at (\xb,\ysplit) {};
\node[dory io, anchor=north] at (\xb,\doryLlab) {Next layer};

\node[text=doryCond!85!black, anchor=south] at (\xc,7.0) {$c$};
\draw[dory condflow] (\xc,7.0) -- (\xc,0 |- n5.east) -- (n5.east);
\foreach \n in {n2,n3}
  \draw[dory condflow] (\xc,0 |- \n.east) -- (\n.east);
\end{scope}
\doryframe{bb}{0.141cm}{4.541cm}
\end{tikzpicture}%
    \caption{Conditioned Layer}
    \label{fig:dory2_cond_layer}
  \end{subfigure}\hfill
  \begin{subfigure}[t]{6cm}
    \centering
\begin{tikzpicture}[dory]
\begin{scope}[local bounding box=bb]
\def\cz{5.35}\def\cv{6.25}\def\ck{7.15}\def\cq{8.05}\def\crho{8.95}\def\calpha{9.9}
\node[dory box, minimum width=5.4cm] (inp) at (7.65,\doryLtop) {In proj.};
\draw[dory flow] (inp.north |- 0,\doryLin) -- (inp);
\node[anchor=west, dory io] at ($(inp.north |- 0,\doryLin)+(.05,-.05)$) {$\hat x$};

\node[dory box, minimum width=2.55cm] (conv) at (7.15,6.4)
  {\fontsize{7.5}{9}\selectfont Causal conv\\\fontsize{7.5}{9}\selectfont then SiLU};
\node[dory box, minimum width=.75cm, minimum height=.5cm] (sig) at (\crho,6.4) {$\sigma$};
\node[dory box, minimum width=.8cm, minimum height=.5cm] (dec) at (\calpha,6.4) {\fontsize{7.5}{9}\selectfont Decay};
\node[dory box, minimum width=1.5cm] (l2) at (7.6,5.55) {\fontsize{7.5}{9}\selectfont L2 norm};
\node[dory gdpbox, minimum width=4.5cm, inner ysep=4pt] (dp) at (8.1,\doryLcore)
  {\textbf{Gated DeltaProduct}\\[1pt]
   \fontsize{7.5}{9}\selectfont per token $t$: $S\leftarrow\alpha_t\,S$\\
   \fontsize{7.5}{9}\selectfont $S\leftarrow S-\rho_{j}\,\mathbf{k}_{j}\big(\mathbf{k}_{j}^{\top}S-\mathbf{v}_{j}^{\top}\big),\ j=1,2,3$\\
   \fontsize{7.5}{9}\selectfont $\mathbf{o}_t=S^{\top}\mathbf{q}_t$};
\node[dory box, minimum width=3.1cm] (gn) at (6.7,\doryLnorm)
  {\fontsize{7.5}{9}\selectfont RMSNorm$\big(\mathbf{o}\odot\mathrm{SiLU}(z)\big)$};
\node[dory box, minimum width=2.2cm] (outp) at (6.7,\doryLout) {Out proj.};

\begin{scope}[>={Triangle[length=1.3mm,width=1.15mm]}]
\draw[dory flow] (\cz,0 |- inp.south) -- (\cz,0 |- gn.north);
\node[anchor=west, dory small] at (\cz+.03,6.96) {$z$};
\foreach \x/\lab in {\cv/V,\ck/K,\cq/Q} {
  \draw[dory flow] (\x,0 |- inp.south) -- (\x,0 |- conv.north);
  \node[anchor=west, dory small] at (\x+.03,6.96) {$\lab$};
}
\draw[dory flow] (\crho,0 |- inp.south) -- (sig);
\draw[dory flow] (\calpha,0 |- inp.south) -- (dec);
\foreach \x in {\ck,\cq} {
  \draw[dory flow] (\x,0 |- conv.south) -- (\x,0 |- l2.north);
  \draw[dory flow] (\x,0 |- l2.south) -- (\x,0 |- dp.north);
}
\draw[dory flow] (\cv,0 |- conv.south) -- (\cv,0 |- dp.north);
\draw[dory flow] (sig) -- node[right, dory small]{$\rho_{t,j}$} (\crho,0 |- dp.north);
\draw[dory flow] (dec) -- node[right, dory small]{$\alpha_t$} (\calpha,0 |- dp.north);
\draw[dory flow] (7.2,0 |- dp.south) -- (7.2,0 |- gn.north);
\draw[dory flow] (gn) -- (outp);
\draw[dory flow] (outp) -- ([yshift=-.39cm]outp.south);
\end{scope}
\node[dory io, anchor=north] at ([yshift=-0.33cm]outp.south) {to (a)};
\end{scope}
\doryframe{bb}{4.748cm}{10.748cm}
\end{tikzpicture}%
    \caption{GDP Mixer}
    \label{fig:dory2_gdp}
  \end{subfigure}\hfill
  \begin{subfigure}[t]{3.2cm}
    \centering
\begin{tikzpicture}[dory]
\begin{scope}[local bounding box=bb]
\def\cqa{11.65}\def\cka{12.5}\def\cva{13.35}
\node[dory box, minimum width=2.6cm] (qkv) at (12.5,\doryLtop) {QKV proj.};
\draw[dory flow] (qkv.north |- 0,\doryLin) -- (qkv);
\node[anchor=west, dory io] at ($(qkv.north |- 0,\doryLin)+(.05,-.05)$) {$\hat x$};
\node[dory attnbox, minimum width=2.6cm, inner ysep=4pt] (att) at (12.5,\doryLcore)
  {\textbf{Grouped-Query}\\\textbf{Attention}\\[1pt]
   {\fontsize{7}{8.4}\selectfont No positional encoding}};
\node[dory box, minimum width=2.2cm] (aout) at (12.5,\doryLout) {Out proj.};
\begin{scope}[>={Triangle[length=1.3mm,width=1.15mm]}]
\foreach \x/\lab in {\cqa/Q,\cka/K,\cva/V} {
  \draw[dory flow] (\x,0 |- qkv.south) -- (\x,0 |- att.north);
  \node[anchor=west, dory small] at (\x+.03,6.6) {$\lab$};
}
\draw[dory flow] (att) -- (aout);
\draw[dory flow] (aout) -- ([yshift=-.39cm]aout.south);
\end{scope}
\node[dory io, anchor=north] at ([yshift=-0.33cm]aout.south) {to (a)};
\end{scope}
\doryframe{bb}{10.909cm}{14.109cm}
\end{tikzpicture}%
    \caption{Attention}
    \label{fig:dory2_attention}
  \end{subfigure}\hfill
  \begin{subfigure}[t]{2.25cm}
    \centering
\begin{tikzpicture}[dory]
\begin{scope}[local bounding box=bb]
\def\cm{15.475}
\node[dory box, minimum width=1.6cm] (up) at (\cm,\doryLtop) {Up proj.};
\draw[dory flow] (up.north |- 0,\doryLin) -- (up);
\node[anchor=west, dory io] at ($(up.north |- 0,\doryLin)+(.05,-.05)$) {$\hat x$};
\node[dory mlpbox, minimum width=1.6cm, inner ysep=3.5pt] (act) at (\cm,\doryLcore)
  {Squared\\ReLU};
\node[dory box, minimum width=1.6cm] (down) at (\cm,\doryLout) {Down proj.};
\begin{scope}[>={Triangle[length=1.3mm,width=1.15mm]}]
\draw[dory flow] (up) -- (act);
\draw[dory flow] (act) -- (down);
\draw[dory flow] (down) -- ([yshift=-.39cm]down.south);
\end{scope}
\node[dory io, anchor=north] at ([yshift=-0.33cm]down.south) {to (a)};
\end{scope}
\doryframe{bb}{14.35cm}{16.6cm}
\end{tikzpicture}%
    \caption{MLP}
    \label{fig:dory2_mlp}
  \end{subfigure}
  \caption{Inside a \ourmodel layer. (a)~Every layer of $\mathcal{R}_\theta$ and $\mathcal{O}$ wraps its mixer $f$ in the loop-conditioned modulation of Eq.~\ref{eq:dory2_layer_modulation}, computed from $c$, which is $c_i$ in loop $i$ and $c_k$ in $\mathcal{O}$. Input-block layers have the same pre-norm residual form without the conditioned steps. (b)~Gated DeltaProduct mixer with 96 value heads that share 8 query and key groups. For each token, the state of every value head is multiplied by a decay $\alpha_t\in(0,1)$ and then takes three Householder steps with write strengths $\rho_{t,j}=\sigma(\cdot)$, after which the query reads it. (c)~Causal grouped-query attention without positional encoding. (d)~MLP with a squared-ReLU activation and no gating.}
  \label{fig:dory2_layers}
\end{figure}

The 52 layers comprise 23 Gated DeltaProduct (GDP)~\citep{siems2025deltaproduct}, 6 self-attention, and 23 MLP layers as shown in Figure~\ref{fig:dory2_layout}. Only three of the six attention layers lie in the recurrent block, so most of the repeated computation runs in GDP and MLP layers, whose per-token cost does not grow with context length. Each layer is a pre-norm residual block, $y=x+f(\operatorname{RMSNorm}(x))$, whose mixer $f$ is a GDP, attention, or MLP layer (Figure~\ref{fig:dory2_layers}). A GDP layer mixes tokens through a fixed-size matrix state per head, which decays at every token and is then updated by three Householder steps with write strengths in $(0,1)$, so every Householder factor has only positive eigenvalues. Attention layers use grouped-query attention without positional encoding, and MLP layers use an ungated squared-ReLU activation. Linear layers have no bias. Table~\ref{tab:dory2_config} summarizes the model configuration.

\begin{table}[htb]
  \caption{\ourmodel configuration. Effective depth follows Eq.~\ref{eq:dory2_effective_depth}.}
  \label{tab:dory2_config}
  \centering
  \small
  \begin{tabular}{@{}ll@{}}
  \toprule
  \rowcolor{black!5}
  \multicolumn{2}{@{}l}{\textbf{Structure}} \\
  Total parameters & 4.12B \\
  Unique layers (GDP / Attention / MLP) & 52 (23 / 6 / 23) \\
  Partition ($\mathcal{I}$ / $\mathcal{R}_{\theta}$ / $\mathcal{O}$) & 14 / 24 / 14 \\
  Effective depth at $k=1,2,3,4$ loops & 52, 76, 100, 124 \\
  \midrule
  \rowcolor{black!5}
  \multicolumn{2}{@{}l}{\textbf{Layers}} \\
  Hidden size $d$ & 3,072 \\
  GDP value heads / head dim. & 96 / 32 \\
  GDP query-key groups / head dim. & 8 / 64 \\
  GDP Householder steps / conv. width & 3 / 4 \\
  Attention query heads / KV groups / head dim. & 24 / 8 / 128 \\
  MLP intermediate size & 12,288 \\
  \midrule
  \rowcolor{black!5}
  \multicolumn{2}{@{}l}{\textbf{Loop Conditioning}} \\
  Conditioning dim. / low-rank dim.\ $r$ & 256 / 256 \\
  \midrule
  \rowcolor{black!5}
  \multicolumn{2}{@{}l}{\textbf{Vocabulary and Context}} \\
  Vocabulary size / Embeddings & 131,072 / Untied \\
  Maximum context length & 262,144 \\
  \bottomrule
  \end{tabular}
\end{table}

\subsection{Loop State Update}
\label{sec:arch_loop_update}

At each loop $i=1,\ldots,k$, the model adds $h^{\mathrm{in}}$ to the current state and passes the result through the recurrent block:
$$
  \tilde{s}_i = s_{i-1} + h^{\mathrm{in}}, \qquad
  r_i = \mathcal{R}_{\theta}(\tilde{s}_i)
$$
This re-injection gives every loop direct access to the input-block output. Section~\ref{sec:arch_loop_conditioning} extends this map with loop conditioning.

The recurrent state is then updated with an adaptive-delta rule~\citep{ladhak2026elr}, which treats $r_i-s_{i-1}$ as a proposed revision and learns how far the state moves along it:
\begin{equation}
  \beta_i = \sigma(W_{\beta}\tilde{s}_i + b_{\beta}) \odot \operatorname{softplus}(\gamma), \qquad
  s_i = s_{i-1} + \beta_i \odot (r_i - s_{i-1})
  \label{eq:dory2_adaptive_delta}
\end{equation}
Here $\odot$ denotes elementwise multiplication, and $\operatorname{softplus}(\gamma)$ is a learned per-channel base rate that the sigmoid gate scales for each token and channel. A token whose representation has settled can take a small step, while a token that needs more refinement can take a large one. The parameters $W_{\beta}$, $b_{\beta}$, and $\gamma$ are shared across loops and add $d^2+2d$ parameters for hidden size $d$. We initialize all three to zero, giving an initial step size of about 0.35.

\subsection{Loop Conditioning}
\label{sec:arch_loop_conditioning}

Loop conditioning gives the recurrent block explicit information about its position within the requested loop budget. For example, the second loop is the final step in a two-loop request but only the halfway point in a four-loop request. Following \citet{ladhak2026elr} and prior looped language models~\citep{jeddi2026loopformer}, \ourmodel describes loop $i$ by its progress $\tau_i=i/k$ and the budget $\kappa=k/K$, where $K=4$ is the maximum training loop count. The two second loops above thus differ in $(\tau,\kappa)$, which is $(1,0.5)$ in the first case and $(0.5,1)$ in the second. An MLP maps sinusoidal embeddings $\phi$ of both quantities to a 256-dimensional conditioning vector:
$$
  c_i = \operatorname{MLP}\big(\operatorname{concat}[\phi(\tau_i),\phi(\kappa)]\big)
$$
The recurrent block receives $c_i$ at loop $i$, the output block receives $c_k$, computed with $(\tau,\kappa)=(1,k/K)$, and the input block is unconditioned.

\paragraph{Per-layer modulation.}
Following AdaLN~\citep{peebles2023scalable} and FiLM~\citep{perez2018film}, and as in \citet{ladhak2026elr}, the conditioning vector $c$ modulates every layer of $\mathcal{R}_{\theta}$ and $\mathcal{O}$ (Figure~\ref{fig:dory2_cond_layer}), replacing the pre-norm form of Section~\ref{sec:arch_overview} with
\begin{equation}
  \begin{aligned}
    \tilde{x} &= \big(1+\lambda(c)\big)\odot\operatorname{RMSNorm}(x)+\mu(c) \\
    \hat{x} &= \tilde{x}+A\big(g(c)\odot B\tilde{x}\big) \\
    y &= x+\big(1+\omega(c)\big)\odot f(\hat{x})
  \end{aligned}
  \label{eq:dory2_layer_modulation}
\end{equation}
The first line scales and shifts the normalized input, the second adds a low-rank correction whose components are gated per loop, and the third scales the mixer output before the residual addition. Here $\lambda$, $\mu$, $g$, and $\omega$ are linear heads of $c$, and $B\in\mathbb{R}^{r\times d}$ and $A\in\mathbb{R}^{d\times r}$ are projections of rank $r=256$. All of them are specific to each layer and shared across loops.

\paragraph{Loop entry and exit.}
Conditioning also controls how the state enters and leaves $\mathcal{R}_{\theta}$ (Figure~\ref{fig:dory2_loop}). From the second loop onward, entry modulation renormalizes $\tilde{s}_i$ and re-injects $h^{\mathrm{in}}$ with a loop-dependent weight:
$$
  z_i =
  \begin{cases}
    \tilde{s}_i & i=1 \\
    \big(1+\lambda_e(c_i)\big)\odot\operatorname{RMSNorm}(\tilde{s}_i)+\mu_e(c_i)+\eta(c_i)\odot h^{\mathrm{in}} & i\geq2
  \end{cases}
$$
The first loop therefore receives $z_1=2h^{\mathrm{in}}$, the same input as without conditioning. At exit, a loop-dependent factor scales the adaptive-delta step of $r_i=\mathcal{R}_{\theta}(z_i, c_i)$, while the gate $\beta_i$ of Eq.~\ref{eq:dory2_adaptive_delta} still reads the unmodulated $\tilde{s}_i$:
$$
  s_i = s_{i-1}+\big(\pi_i+g_{\mathrm{exit}}(c_i)\big)\odot\beta_i\odot(r_i-s_{i-1}),
  \qquad \pi_1=1,\quad \pi_{i>1}=0
$$
All conditioning heads are initialized to zero. Per-layer modulation is then the identity, the first loop reproduces the unconditioned update, and later loops leave the state unchanged. Conditioning can therefore be added to a trained one-loop checkpoint without changing its function at any $k$ (Section~\ref{sec:pretraining}). Since $c_i$ depends only on $(i,k)$, the conditioning vectors and head outputs can be precomputed for inference.

\section{Pretraining}
\label{sec:pretraining}

In this section, we describe the data, optimization, and loop schedule used to pretrain \ourbasemodel, followed by the long-context extension phase.

\subsection{Data and Optimization}
\label{sec:pretraining_data_and_optimization}
We pretrain \ourbasemodel in BF16 using Megatron-LM for 7T tokens. We use the pretraining data of Nemotron~3 Ultra~\citep{nvidia2026nemotron3ultra}, following its two-phase curriculum~\citep{feng2024maximizedataspotentialenhancing}: a phase-1 mixture that favors diversity, followed by a phase-2 mixture that favors quality. The first approximately 3.1T tokens (44\%) use the phase-1 mixture and the remaining approximately 3.9T tokens (56\%) use the phase-2 mixture. We train at a sequence length of 8,192 with a global batch size of 768 sequences, or 6,291,456 tokens per optimizer step.

We use AdamW with $(\beta_1,\beta_2)=(0.9,0.95)$, weight decay 0.1, and global gradient-norm clipping at 1.0. The learning rate warms up linearly over 33.6B tokens to $1.2\times10^{-3}$, remains constant, and follows a $1-\sqrt{\cdot}$ decay to $1.2\times10^{-5}$ over the final 15\% of training tokens.

\subsection{Training with Loops}
\label{sec:pretraining_training_with_loops}
Following the delayed mixed-depth schedule of \citet{ladhak2026elr}, we pretrain at one loop for the first half of the token budget and with mixed loop counts for the second half. Both phases share the backbone and the adaptive-delta gate (Section~\ref{sec:arch_loop_update}), so the gate is trained from the start. The switch at 3.5T tokens is independent of the data-mixture transition and falls within phase~2. At the switch, we restore the model weights, optimizer state, and learning-rate schedule from the one-loop checkpoint and add the zero-initialized loop-conditioning heads (Section~\ref{sec:arch_loop_conditioning}). At initialization, the conditioned model therefore reproduces the one-loop checkpoint's output at every $k$.

In the mixed-depth phase, a single loop count $k$ is drawn uniformly from $\{1,2,3,4\}$ for each microbatch and shared by all data-parallel ranks. Uniform sampling alone improves accuracy at $k>1$ but reduces one-loop accuracy~\citep{ladhak2026elr}. We therefore apply a one-loop rank override with fraction $f=0.1$: on every microbatch, a rotating contiguous group of $\operatorname{round}(fN_{\mathrm{DP}})$ of the $N_{\mathrm{DP}}$ data-parallel ranks runs exactly one loop, while the remaining ranks run the sampled $k$. Because gradients are averaged across ranks before each optimizer step, every microbatch with sampled $k>1$ contributes both one-loop and $k$-loop gradients to the update. A rank thus runs one loop with nominal probability $p_1=f+(1-f)/4=0.325$, and the nominal mean loop count is $\bar{k}=2.35$. We backpropagate the next-token loss through all executed loops without truncation.

At $\bar{k}=2.35$, a mixed-depth step executes about $D_{\mathrm{eff}}(\bar{k})/D_{\mathrm{eff}}(1)\approx1.62$ times the layers of a one-loop step (Eq.~\ref{eq:dory2_effective_depth}). Applied to half of the tokens, the schedule has an estimated layer-execution cost of about $1.31\times$ that of pretraining at one loop throughout.

\subsection{Long-Context Extension}
\label{sec:pretraining_long_context_extension}
Starting from the 7T-token checkpoint, we extend the context length from 8,192 to 262,144 tokens with an additional 50B tokens of training, keeping the mixed-depth schedule and one-loop rank override of the second pretraining phase. We continue the pretraining objective on a long-context data blend similar to Nemotron 3.5 Super~\citep{nvidia2026nemotron35super}.

In this phase, we load only the model weights and reset the optimizer, scheduler, RNG, and iteration state. We train at a constant learning rate of $1.2\times10^{-5}$ without warmup. Reducing the global batch size from 768 to 24 sequences preserves 6,291,456 tokens per step.

We refer to the resulting checkpoint as \ourbasemodel, which serves as the starting point for post-training.

\subsection{Base Model Evaluations}
\label{sec:pretraining_base_model_evaluations}

We evaluate \ourbasemodel after the long-context extension, at approximately 7.05T training tokens. Table~\ref{tab:base_model_benchmarks} reports ten benchmarks for a single checkpoint run at loop counts $k\in\{1,2,3,4\}$. The benchmarks cover general knowledge (MMLU~\citep{hendrycks2021measuringmassivemultitasklanguage}, MMLU-Pro~\citep{wang2024mmluprorobustchallengingmultitask}), mathematical reasoning (GSM8K~\citep{cobbe2021trainingverifierssolvemath}, MATH-500~\citep{hendrycks2021measuringmathematicalproblemsolving,lightman2023lets}), code generation (HumanEval~\citep{chen2021evaluatinglargelanguagemodels}, MBPP-Sanitized~\citep{austin2021programsynthesislargelanguage}), commonsense reasoning (ARC-Challenge~\citep{Clark2018ThinkYH}, HellaSwag~\citep{zellers2019hellaswagmachinereallyfinish}, WinoGrande~\citep{sakaguchi2019winograndeadversarialwinogradschema}), and reading comprehension (RACE-H~\citep{lai-etal-2017-race}).

\begin{table}[t!]
\centering
\small
\setlength{\tabcolsep}{6pt}
\renewcommand{\arraystretch}{1.15}
\begin{adjustbox}{max width=0.95\textwidth}
\begin{tabular}{lr|cccc}
\toprule
\textbf{Task} & \textbf{Metric} &
\multicolumn{4}{c}{\textbf{\ourbasemodel}} \\
\cmidrule(lr){3-6}
& \textbf{Inference loops} & \textbf{1} & \textbf{2} & \textbf{3} & \textbf{4} \\
\rowcolor{black!5}
\multicolumn{6}{l}{\textbf{General Knowledge}} \\
MMLU (Str) & \textit{5-shot EM} & 66.3 & 71.4 & 73.6 & 74.5 \\
MMLU-Pro & \textit{5-shot CoT EM} & 45.6 & 53.9 & 57.5 & 58.5 \\
\midrule

\rowcolor{black!5}
\multicolumn{6}{l}{\textbf{Mathematical Reasoning}} \\
GSM8K & \textit{8-shot CoT, Math-Verify} & 77.3 & 88.1 & 89.6 & 90.8 \\
MATH-500 & \textit{4-shot, Math-Verify} & 61.4 & 70.6 & 68.8 & 71.4 \\
\midrule

\rowcolor{black!5}
\multicolumn{6}{l}{\textbf{Code Generation}} \\
HumanEval & \textit{0-shot pass@1, $n=32$} & 58.9 & 69.9 & 71.0 & 71.7 \\
MBPP-Sanitized & \textit{3-shot pass@1, $n=32$} & 62.4 & 71.1 & 70.9 & 71.9 \\
\midrule

\rowcolor{black!5}
\multicolumn{6}{l}{\textbf{Commonsense Reasoning}} \\
ARC-Challenge (Llama) & \textit{25-shot acc\_norm} & 83.9 & 89.4 & 91.6 & 92.0 \\
HellaSwag & \textit{10-shot acc\_norm} & 77.3 & 79.4 & 80.3 & 80.6 \\
WinoGrande & \textit{5-shot acc} & 72.9 & 78.3 & 80.0 & 81.1 \\
\midrule

\rowcolor{black!5}
\multicolumn{6}{l}{\textbf{Reading Comprehension}} \\
RACE-H$^{\dagger}$ & \textit{0-shot acc} & 81.6 & 88.0 & 88.9 & 89.2 \\
\bottomrule
\end{tabular}
\end{adjustbox}
\caption{Base-model evaluation results for \textbf{\ourbasemodel} at various loop counts. EM denotes the task's exact-match metric, and acc\_norm denotes length-normalized multiple-choice accuracy. For code tasks, $n$ is the number of sampled completions per problem used to estimate pass@1. $^{\dagger}$RACE-H scores only the final question of each passage.}
\label{tab:base_model_benchmarks}
\end{table}

\paragraph{Evaluation setup.}
We use NVIDIA's fork of the LM Evaluation Harness%
\footnote{Upstream harness: \url{https://github.com/EleutherAI/lm-evaluation-harness}.}
through the Megatron-LM completions server, with raw base-model prompts and no chat template or system instruction. All evaluations use the full test or validation split. Generative tasks use greedy decoding, except the code tasks, which sample at temperature 0.01 and top-$p=0.95$ and report pass@1 as the mean fraction of passing completions over $n$ samples per problem. GSM8K and MATH-500 are graded with Math-Verify.%
\footnote{\url{https://github.com/huggingface/Math-Verify}.}
For code, we apply the EvalPlus sanitizer~\citep{Liu_Is_Your_Code_2023} but execute the original HumanEval and MBPP tests rather than the HumanEval+ and MBPP+ tests. ARC-Challenge, HellaSwag, and WinoGrande are multiple-choice likelihood evaluations. Two protocols differ from common practice. MMLU is scored by exact match on a generated answer letter rather than by likelihood, and we report the question-weighted aggregate over its 57 subjects. RACE-H scores only the final question of each passage, with the preceding questions and their gold answers included in the prompt, so its scores are not directly comparable to all-question RACE results.

\section{Post-Training}
\label{sec:post_training}

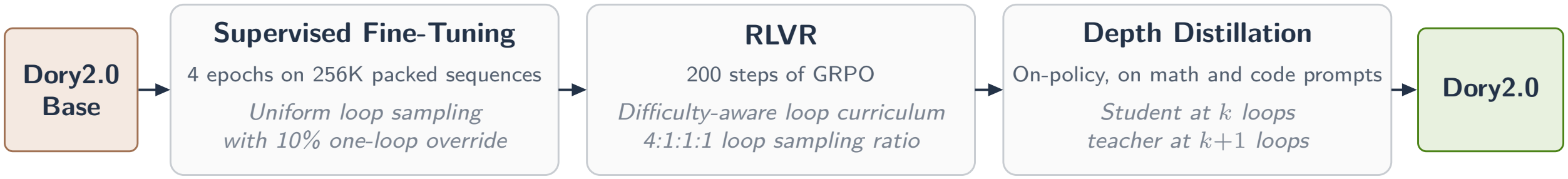
\begin{figure}[H]
  \centering
\begin{tikzpicture}[dory]
\def\yt{1.8}    
\def\ym{0.9}   

\newcommand{\ptstage}[4]{%
  \draw[pt stage] (#1,0) rectangle ++(4.1,\yt);
  \node[font=\sffamily\bfseries\fontsize{8.5}{10}\selectfont] at (#1+2.05,\yt-.32) {#2};
  \node[text=doryInk!78, font=\sffamily\fontsize{6.6}{8}\selectfont] at (#1+2.05,\yt-.75) {#3};
  \node[dory small, align=center, text=doryInk!60, font=\sffamily\itshape\fontsize{7}{8.4}\selectfont]
    at (#1+2.05,\yt-1.3) {#4};
}

\node[pt end, dory tok, text width=1.25cm] (base) at (0.75,\ym) {\textbf{\ourmodel}\\\textbf{Base}};
\node[pt end, draw=doryGate!85!black, fill=doryGate!14, text width=1.38cm] (final) at (15.75,\ym)
  {\textbf{\ourmodel}};

\ptstage{1.8}{Supervised Fine-Tuning}{4 epochs on 256K packed sequences}{Uniform loop sampling\\with 10\% one-loop override}
\ptstage{6.2}{RLVR}{200 steps of GRPO}{Difficulty-aware loop curriculum\\4:1:1:1 loop sampling ratio}
\ptstage{10.6}{Depth Distillation}{On-policy, on math and code prompts}{Student at $k$ loops\\teacher at $k{+}1$ loops}

\draw[dory flow] (base.east) -- (1.8,\ym);
\draw[dory flow] (5.9,\ym) -- (6.2,\ym);
\draw[dory flow] (10.3,\ym) -- (10.6,\ym);
\draw[dory flow] (14.7,\ym) -- (final.west);
\end{tikzpicture}
  \caption{Overview of the post-training pipeline of \ourmodel.}
  \label{fig:pt_pipeline}
\end{figure}

Post-training adapts \ourbasemodel to instruction following, reasoning, and agentic tasks through three stages (Figure~\ref{fig:pt_pipeline}). Supervised fine-tuning (SFT) teaches the chat format, reasoning, and tool use (Section~\ref{sec:post_training_sft}). Reinforcement learning with verifiable rewards (RLVR) then improves performance across coding, agentic, reasoning, long-context, and instruction-following tasks (Section~\ref{sec:post_training_rlvr}). Finally, depth distillation, a stage specific to looped models, trains the model at fewer loops to match the same model at more loops (Section~\ref{sec:post_training_depth_distillation}). All three stages train at multiple loop counts, so a single checkpoint continues to support inference at one through four loops. SFT and RLVR follow the recipe of Dory1.0~\citep{fishman2026dory}, while depth distillation is new to \ourmodel. The resulting checkpoint is \ourmodel.

\subsection{Supervised Fine-Tuning}
\label{sec:post_training_sft}

\paragraph{Data and chat format.}
Starting from the long-context checkpoint (Section~\ref{sec:pretraining_long_context_extension}), we fine-tune on the text-only post-training data of Nemotron~3.5 Super~\citep{nvidia2026nemotron35super}, packed offline into sequences of 262,144 tokens. The blend contains both thinking and non-thinking responses, so \ourmodel supports both modes. For thinking examples, the prompt ends with an open \texttt{<think>} tag, and the model generates a reasoning trace followed by \texttt{</think>} and the final response. For non-thinking examples, the prompt supplies an empty \texttt{<think></think>} block, and the model responds directly. The chat template delimits messages with \texttt{<|im\_start|>} and \texttt{<|im\_end|>} and lists the available tools in the system message. The model calls tools with XML-style \texttt{<tool\_call>} blocks, and tool results return in \texttt{<tool\_response>} blocks inside user-formatted messages. We optimize token-level cross-entropy on assistant tokens only, including the reasoning trace and the closing \texttt{</think>} tag, and mask system, user, and tool tokens from the loss.

\paragraph{Training setup.}
We train for four epochs in BF16 using Megatron-LM, with a global batch size of 48 packed sequences. We use AdamW with $(\beta_1,\beta_2)=(0.9,0.95)$, weight decay 0.1, and gradient-norm clipping at 1.0. The learning rate reaches $2\times10^{-5}$ after a 50-step warmup and stays constant thereafter. We load only the model weights and start from a fresh optimizer state. Table~\ref{tab:pt_hparams} lists all post-training hyperparameters.

\paragraph{Loop schedule.}
SFT keeps the loop schedule of the mixed-depth pretraining phase (Section~\ref{sec:pretraining_training_with_loops}). Each microbatch draws one loop count $k$ uniformly from $\{1,2,3,4\}$, shared by all data-parallel ranks, and a rotating 10\% of the ranks run exactly one loop. A rank therefore runs one loop with nominal probability $p_1=0.325$, and the nominal mean loop count is $\bar{k}=2.35$.

\subsection{Reinforcement Learning with Verifiable Rewards}
\label{sec:post_training_rlvr}

\paragraph{Environments and rewards.}
Starting from the SFT checkpoint, we train with reinforcement learning across 23 single-step environments covering coding, agentic tasks, reasoning, long-context question answering, instruction following, structured outputs, and safety. Each environment scores responses with its own reward function, either a programmatic verifier or an LLM judge. For LLM-based rewards, we use Qwen3-235B-A22B-Instruct-2507\footnote{\url{https://huggingface.co/Qwen/Qwen3-235B-A22B-Instruct-2507}} to score the policy's responses.

\paragraph{Reward profiling and data selection.}
Before training, we profile candidate prompts with the SFT checkpoint at one loop. For each prompt, we sample eight responses and grade them with the environment's reward function. We keep prompts whose mean reward lies strictly between 0 and 1, excluding those with consistently zero or full reward across the eight sampled responses, and record each prompt's mean reward for the loop curriculum below. We then rebalance the data by oversampling targeted environments and drop prompts that do not fit the training context. The final mixture is about 47\% agentic tasks, 27.5\% reasoning and coding, 8.1\% long-context question answering, and 17.4\% instruction following, safety, and other domains.

\paragraph{Training setup.}
We train for 200 steps with asynchronous group relative policy optimization (GRPO)~\citep{grpo} in NeMo RL~\citep{nemo-rl}. Each step samples 384 prompts and generates 16 responses per prompt, for 6,144 rollouts per step. We use Adam with $(\beta_1,\beta_2)=(0.9,0.999)$, a constant learning rate of $4\times10^{-6}$ without warmup, no weight decay, and gradient-norm clipping at 1.0. Rollouts use temperature 1.0 and top-$p=1.0$ within a 65,536-token context.

\paragraph{Loop sampling.}
Rollouts are generated by separate vLLM worker pools, each running a fixed loop count $k\in\{1,2,3,4\}$. Each prompt is assigned one loop count before rollout expansion, and all 16 responses in its GRPO group use that count. Within each step, prompt quotas are based on weights of 4:1:1:1 for $k=1,2,3,4$, which favors the one-loop rollouts that are fastest to generate.

\paragraph{Difficulty-aware loop curriculum.}
We assign prompts to loop counts with the difficulty-aware loop curriculum of Dory1.0~\citep{fishman2026dory}, which routes harder prompts to deeper loops more often. Within each batch, let $q_i$ be the midpoint quantile of prompt $i$'s profiled mean reward, with tied prompts sharing a quantile. We mix it with a uniform random draw to form a routing score,
\begin{equation}
  s_i = \alpha q_i + (1-\alpha)u_i, \qquad u_i\sim\mathrm{Uniform}(0,1).
\end{equation}
Prompts with the lowest scores fill the $k=4$ slots first, then $k=3$ and $k=2$, and the remaining prompts run at $k=1$, preserving the allocated per-loop quotas. At $\alpha=1$, routing follows difficulty order with random tie-breaking. At $\alpha=0$, it is uniformly random subject to the per-loop quotas. We use $\alpha=0.3$, which biases harder prompts toward deeper loops while retaining substantial randomness. Using an earlier SFT checkpoint of Dory1.0, \citet{fishman2026dory} show that this curriculum improves agentic, coding, and long-context benchmarks at both one and four loops.

\subsection{Depth Distillation}
\label{sec:post_training_depth_distillation}

A looped model supporting variable depth offers increasing accuracy from a single checkpoint as more loops are used at inference. After RLVR, \ourmodel at $k=4$ leads $k=1$ by 19.6 points on average over the full evaluation suite (Section~\ref{sec:post_training_evaluation}).
This gap presents an opportunity: the higher loop counts of the model can be used as a teacher for its lower ones. We introduce depth distillation, which uses this internal teacher to improve accuracy at lower loop counts.

Depth distillation is a form of on-policy distillation (OPD)~\citep{agarwal2024onpolicy,lu2025onpolicydistillation}. Standard OPD relies on a separate, larger teacher, which must be served throughout training and whose style the student tends to adopt. Depth distillation avoids these costs, since the teacher is the model itself. Closest to our approach, LoopOPD~\citep{wang2026loopopd} uses a looped model at a higher loop count as a frozen or moving teacher for the same model at a lower loop count. Depth distillation extends this to a depth ladder that trains several loop counts at once, each taught one loop deeper, with a frozen top rung anchoring the moving teachers. We apply depth distillation using only math and code prompts and observe that it improves accuracy at lower loop counts across the full evaluation suite, with gains extending beyond the training domains, without reducing accuracy at $k=4$ (Section~\ref{sec:post_training_dd_generalization}).

\subsubsection{Method}
\label{sec:post_training_dd_method}

\paragraph{On-policy distillation.}
In OPD~\citep{agarwal2024onpolicy,lu2025onpolicydistillation}, a student $\pi_\theta$ is trained on responses it samples itself, and a teacher $\pi_{\mathrm{T}}$ scores each token of those responses. For a prompt $x$, the student samples $y\sim\pi_\theta(\cdot\mid x)$, and each token $y_t$ receives the log-probability gap between teacher and student as its advantage,
\begin{equation}
  A_t = \log\pi_{\mathrm{T}}(y_t\mid x,y_{<t}) - \log\pi_\theta(y_t\mid x,y_{<t}).
  \label{eq:pt_opd_adv}
\end{equation}
The student then takes a policy-gradient step toward the tokens that the teacher rates higher than it does,
\begin{equation}
  \mathcal{L}_{\mathrm{OPD}}(\theta) = -\,\mathbb{E}_{x,\;y\sim\pi_\theta(\cdot\mid x)}\Big[\sum_{t=1}^{|y|}\operatorname{sg}(A_t)\,\log\pi_\theta(y_t\mid x,y_{<t})\Big],
  \label{eq:pt_opd_loss}
\end{equation}
where $\operatorname{sg}$ is the stop-gradient. Minimizing $\mathcal{L}_{\mathrm{OPD}}$ minimizes the per-token reverse KL divergence $\KL\big(\pi_\theta(\cdot\mid x,y_{<t})\,\|\,\pi_{\mathrm{T}}(\cdot\mid x,y_{<t})\big)$ along the student's own samples, with the sampled token's log-ratio as a single-sample estimate. Unlike GRPO in the RLVR stage (Section~\ref{sec:post_training_rlvr}), OPD needs no verifier or reward model and replaces the sequence-level reward advantage with a dense per-token advantage.

\paragraph{Depth distillation.}
Let $\pi^{(k)}_\theta$ denote the model that applies the recurrent block $\mathcal{R}_\theta$ $k$ times. Depth distillation is OPD in which the student is $\pi^{(k)}_\theta$ and the teacher is the same model at a larger loop count $k'>k$. The advantage of a response $y\sim\pi^{(k)}_\theta(\cdot\mid x)$ is
\begin{equation}
  A^{(k)}_t = \log\pi^{(k')}_{\theta_{\mathrm{T}}}(y_t\mid x,y_{<t}) - \log\pi^{(k)}_\theta(y_t\mid x,y_{<t}),
  \label{eq:pt_dd_adv}
\end{equation}
where the teacher weights $\theta_{\mathrm{T}}$ are either the starting weights $\theta_0$ or the current weights $\theta$, as described below. Training can use several student loop counts at once. With $\mathcal{S}$ the set of student loop counts and $w_k$ the fraction of responses sampled at $k\in\mathcal{S}$, with $\sum_{k\in\mathcal{S}}w_k=1$, the loss is
\begin{equation}
  \mathcal{L}_{\mathrm{DD}}(\theta) = -\sum_{k\in\mathcal{S}} w_k\,\mathbb{E}_{x,\;y\sim\pi^{(k)}_\theta(\cdot\mid x)}\Big[\sum_{t=1}^{|y|}\operatorname{sg}\big(A^{(k)}_t\big)\,\log\pi^{(k)}_\theta(y_t\mid x,y_{<t})\Big].
  \label{eq:pt_dd_loss}
\end{equation}
As in RLVR, responses at each $k$ are generated by a separate vLLM worker pool running that loop count. Teacher and student share weights, tokenizer, and chat format, so neither the vocabulary nor the response format needs aligning, and the student is pulled only toward its own deeper behavior. Since all loop counts share $\theta$, every update also changes loop counts that are not in $\mathcal{S}$, including $k=4$.

\paragraph{Frozen and moving teachers.}
A \emph{frozen} teacher uses $\theta_{\mathrm{T}}=\theta_0$, the checkpoint at the start of depth distillation, and gives a fixed target. It runs as a separate log-probability server, one per teacher loop count. A \emph{moving} teacher uses $\theta_{\mathrm{T}}=\operatorname{sg}(\theta)$, the current weights held fixed by the stop-gradient, and is computed as a second forward pass at $k'$ on the training engine, so it needs no additional server. A moving teacher improves as training improves its loop count, which a frozen teacher cannot. However, because teacher and student share weights, a moving teacher also changes with every update to the student, and without a fixed reference the two can drift together.

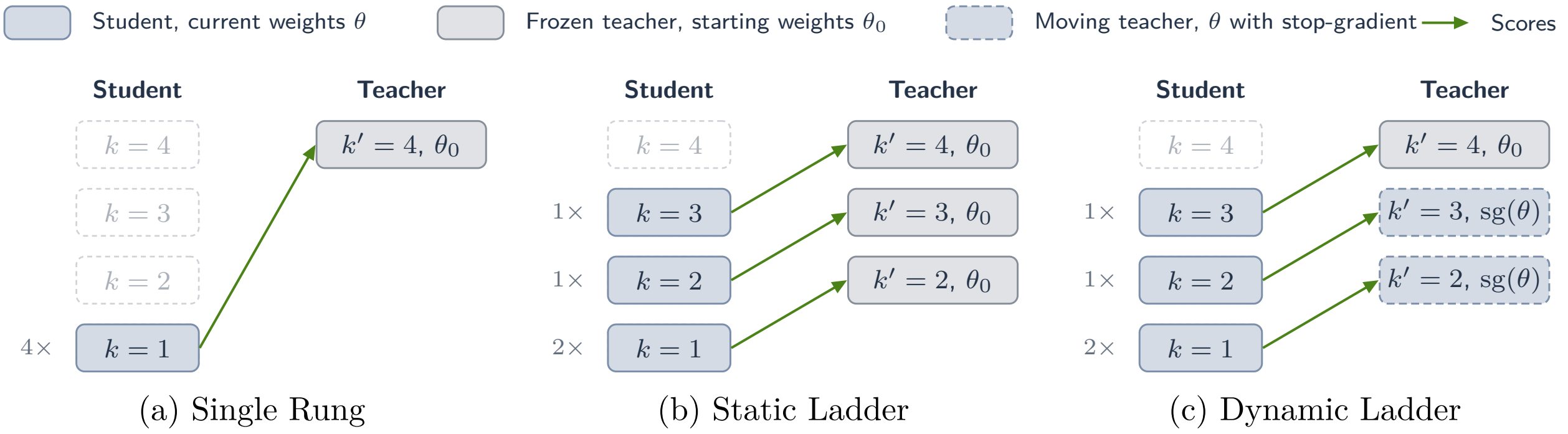
\begin{figure}[t]
  \centering
  \captionsetup[subfigure]{labelsep=space}
\begin{tikzpicture}[dory]
\node[pt student, minimum width=.7cm, minimum height=.35cm] (a) at (0,0) {};
\node[anchor=west, dory small] at (.45,0) {Student, current weights $\theta$};
\node[pt frozen, minimum width=.7cm, minimum height=.35cm] at (4.6,0) {};
\node[anchor=west, dory small] at (5.05,0) {Frozen teacher, starting weights $\theta_0$};
\node[pt moving, minimum width=.7cm, minimum height=.35cm] at (10.0,0) {};
\node[anchor=west, dory small] at (10.45,0) {Moving teacher, $\theta$ with stop-gradient};
\draw[pt score] (14.7,0) -- ++(.5,0);
\node[anchor=west, dory small] at (15.3,0) {Scores};
\end{tikzpicture}\par\medskip
  \begin{subfigure}[t]{0.32\linewidth}
    \centering
\begin{tikzpicture}[dory]
\ptladderframe
\ptstudent{1}{$4\times$}
\ptteacher{4}{frozen}{1}
\end{tikzpicture}
    \caption{Single Rung}
    \label{fig:pt_ladder_single}
  \end{subfigure}\hfill
  \begin{subfigure}[t]{0.32\linewidth}
    \centering
\begin{tikzpicture}[dory]
\ptladderframe
\ptstudent{1}{$2\times$}
\ptstudent{2}{$1\times$}
\ptstudent{3}{$1\times$}
\ptteacher{2}{frozen}{1}
\ptteacher{3}{frozen}{2}
\ptteacher{4}{frozen}{3}
\end{tikzpicture}
    \caption{Static Ladder}
    \label{fig:pt_ladder_static}
  \end{subfigure}\hfill
  \begin{subfigure}[t]{0.32\linewidth}
    \centering
\begin{tikzpicture}[dory]
\ptladderframe
\ptstudent{1}{$2\times$}
\ptstudent{2}{$1\times$}
\ptstudent{3}{$1\times$}
\ptteacher{2}{moving}{1}
\ptteacher{3}{moving}{2}
\ptteacher{4}{frozen}{3}
\end{tikzpicture}
    \caption{Dynamic Ladder}
    \label{fig:pt_ladder_dynamic}
  \end{subfigure}
  \caption{Depth-distillation recipes. Each student loop count $k$ samples answers that a teacher at $k'>k$ scores token by token. Numbers on the left give answers per prompt. (a)~The starting model frozen at $k'=4$ teaches $k=1$. (b)~Each student is taught by the starting model frozen one loop deeper. (c)~The current weights one loop deeper teach $k=1$ and $k=2$, and the frozen $k'=4$ teacher anchors the top rung. Dashed students are not trained directly.}
  \label{fig:pt_depth_ladder}
\end{figure}

\paragraph{Single rung and depth ladder.}
We arrange students and teachers in two ways (Figure~\ref{fig:pt_depth_ladder}). A \emph{single rung} pairs one student loop count with one teacher loop count, such as $k=1$ taught by $k'=4$. A \emph{depth ladder} trains several loop counts at once, each taught by the loop count one above it, $k'=k+1$ for $k\in\mathcal{S}=\{1,2,3\}$. In the \emph{static ladder}, every teacher is frozen. In the \emph{dynamic ladder}, the lower rungs use moving teachers, and the top rung keeps the frozen teacher $\theta_0$ at $k'=4$. This frozen anchor fixes the top of the ladder, so the moving teachers below it cannot drift together.

\paragraph{Training--inference mismatch.}
Responses are sampled by the generation engine, whose probabilities $\pi^{(k)}_{\mathrm{gen}}$ differ slightly from those of the training engine for the same weights. Because responses are collected asynchronously, they may also come from weights one update older. We correct for both with IcePop~\citep{lingteam2025everystep}: each token's term in Equation~\ref{eq:pt_dd_loss} is multiplied by $\operatorname{sg}(\rho_t)$, where $\rho_t=\pi^{(k)}_{\theta}(y_t\mid x,y_{<t})/\pi^{(k)}_{\mathrm{gen}}(y_t\mid x,y_{<t})$, and tokens with $\rho_t$ outside $[0.2, 5]$ are masked.

\paragraph{Loss normalization.}
We average the loss over all response tokens in a batch rather than per response, so longer responses contribute more. The weights $w_k$ act only through the number of responses sampled at each loop count. The advantages are used without a baseline, normalization, or clipping, and the loss has no KL or entropy term.

\subsubsection{Domain Probes}
\label{sec:post_training_dd_probes}

Depth distillation can only help where the model at more loops knows something the model at fewer loops does not, and this gap differs across domains. The model at $k=4$ may solve a competition math problem that the model at $k=1$ gets wrong, while both may call tools equally well. Training on a broad mixture would blur these differences, so we first run short probes, each restricted to one domain, to find where depth distillation improves the model at one loop.

Each probe uses the simplest form of depth distillation, a single rung with a $k=1$ student and the starting model frozen at $k'=4$ as teacher. It trains for 40 steps on the prompts of a single domain (math, science QA, code, or tool use) from the text-only phase-1 multi-domain on-policy distillation (MOPD) prompt blend of Nemotron~3.5 Super~\citep{nvidia2026nemotron35super} (Appendix~\ref{appendix:pt_dd_probes}). Each probe is evaluated at $k=1$ on its domain's benchmarks. We evaluate several checkpoints of each run and report, for each benchmark, the best score among them.

\begin{table}[t]
  \centering
  \small
  \setlength{\tabcolsep}{5pt}
  \renewcommand{\arraystretch}{1.15}
  \begin{tabular}{llrrr}
    \toprule
    \textbf{Probe} & \textbf{Benchmark} & \textbf{Starting model} & \textbf{Best checkpoint} & \textbf{Change} \\
    \midrule
    \multirow{2}{*}{Math} & AIME 2026 & 61.3 & 72.1 & $+10.8$ \\
      & GPQA Diamond & 61.7 & 64.2 & $+2.5$ \\
    \midrule
    Science QA & GPQA Diamond & 61.7 & 63.6 & $+1.9$ \\
    \midrule
    \multirow{2}{*}{Code} & LiveCodeBench v6 & 53.4 & 55.6 & $+2.2$ \\
      & SciCode & 19.6 & 20.9 & $+1.3$ \\
    \midrule
    \multirow{4}{*}{Tool use} & $\tau^3$-Bench Banking & 12.6 & 12.1 & $-0.5$ \\
      & $\tau^2$-Bench & 45.5 & 45.5 & $0.0$ \\
      & Terminal-Bench 2.1 & 10.1 & 11.8 & $+1.7$ \\
      & GDPval (Elo) & 533.8 & 572.3 & $+38.5$ \\
    \bottomrule
  \end{tabular}
  \caption{Domain probes, all evaluated at $k=1$. Each probe trains a $k=1$ student for 40 steps on one domain, with the starting model frozen at $k'=4$ as teacher. The best checkpoint is chosen per benchmark among the evaluated checkpoints. AIME 2026 varies by about $\pm3$ points between runs and GDPval by about $\pm30$ Elo.}
  \label{tab:pt_probe_results}
\end{table}

Table~\ref{tab:pt_probe_results} shows the results. Math gains the most: AIME 2026 rises by 10.8 points, more than three times its run-to-run variation, and a near-duplicate search finds no AIME 2026 problem among the training prompts. The science and code probes gain 1.3 to 2.2 points. Tool use does not improve: Terminal-Bench 2.1 and GDPval each peak once midway through training and then return to their starting scores. Answer length stays close to that of the starting model in every probe, and a further math probe with a frozen $k'=2$ teacher gives similar gains (Appendix~\ref{appendix:pt_dd_probes}). The probes thus set the scope of the full recipes, which train on math and code only.

\subsubsection{Training Recipes}
\label{sec:post_training_dd_recipes}

We compare the three recipes of Figure~\ref{fig:pt_depth_ladder} on 1,178 math and code problems from the MOPD blend and the RLVR prompt set (Section~\ref{sec:post_training_rlvr}), keeping only problems that the starting model solves at $k=4$ but not reliably at $k=1$. Each prompt receives four answers: all at $k=1$ for the single rung, and two at $k=1$ and one each at $k=2$ and $k=3$ for both ladders, so $w_1=\tfrac{1}{2}$ and $w_2=w_3=\tfrac{1}{4}$.

All recipes start from the RLVR checkpoint and train in NeMo RL~\citep{nemo-rl} with the optimizer settings of RLVR (Table~\ref{tab:pt_hparams}). Each step samples 32 prompts, 16 math and 16 code, for a total of 128 answers. We sample answers at temperature 1.0 and top-$p=1.0$ within a 131,072-token context. The single rung and the static ladder train for 64 steps. The dynamic ladder trains for 128 steps in three segments of 64, 32, and 32 steps, and each later segment resumes from the previous segment's final checkpoint with a fresh optimizer state.

We evaluate each recipe at $k=1,\ldots,4$ on five recipe-selection benchmarks: AIME 2026, AIME 2025, GPQA Diamond, LiveCodeBench v6, and SciCode. For each recipe, we select the checkpoint with the highest average over the five benchmarks and four loop counts, which is step 94 for the dynamic ladder. Run-to-run variation of the five-benchmark average is about $\pm0.8$ points.

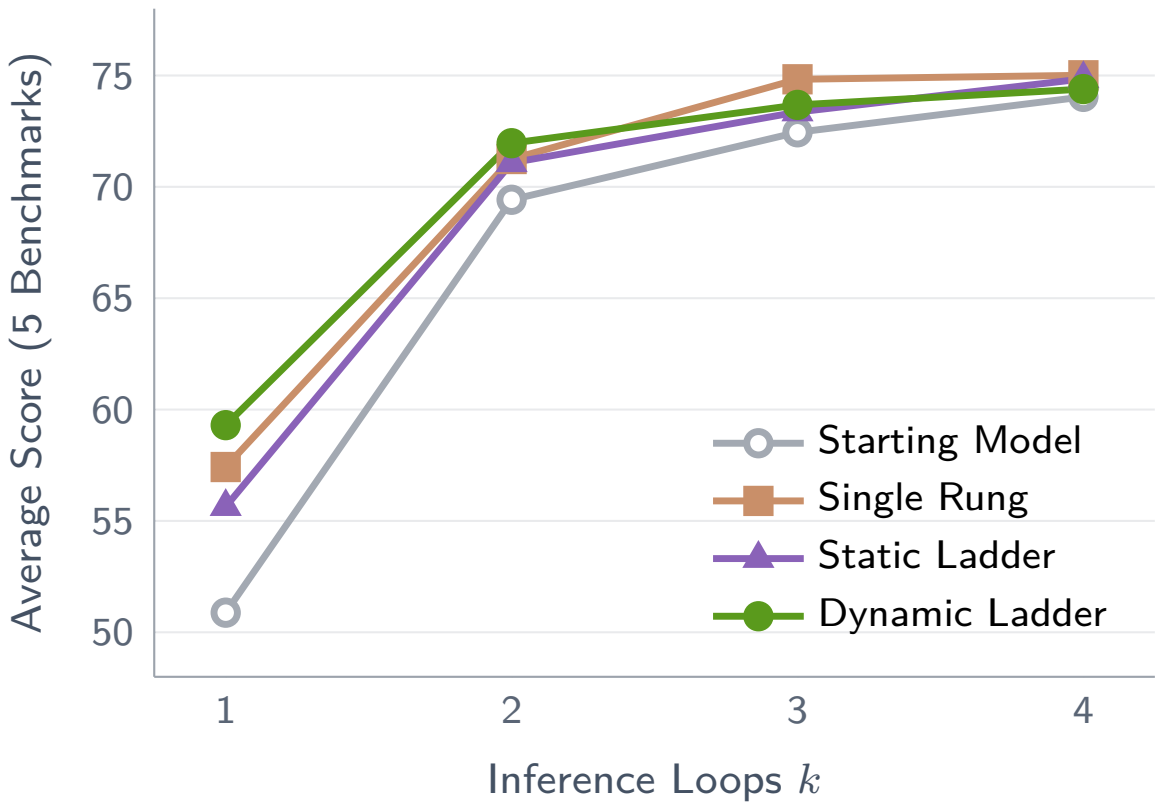
\begin{figure}[t]
  \centering
\begin{tikzpicture}
\begin{axis}[pt axis, width=8.2cm, height=6.0cm,
  xmin=0.75, xmax=4.25, ymin=48, ymax=78, xtick={1,2,3,4}, ytick={50,55,...,75},
  xlabel={Inference Loops $k$}, ylabel={Average Score (5 Benchmarks)},
  legend style={at={(0.98,0.03)}, anchor=south east}]
\addplot[ptStart, mark=*, mark options={fill=white}] coordinates {(1,50.88) (2,69.42) (3,72.45) (4,74.04)};
\addlegendentry{Starting Model}
\addplot[ptSingle, mark=square*] coordinates {(1,57.42) (2,71.25) (3,74.83) (4,75.01)};
\addlegendentry{Single Rung}
\addplot[ptStatic, mark=triangle*] coordinates {(1,55.64) (2,71.08) (3,73.36) (4,74.85)};
\addlegendentry{Static Ladder}
\addplot[ptDynamic, mark=*] coordinates {(1,59.30) (2,71.96) (3,73.68) (4,74.39)};
\addlegendentry{Dynamic Ladder}
\end{axis}
\end{tikzpicture}
  \caption{Average score of the depth-distillation recipes on the five recipe-selection benchmarks at each loop count. Table~\ref{tab:pt_dd_recipes} lists all scores.}
  \label{fig:pt_recipes}
\end{figure}

Every recipe improves the lower loop counts and stays within one point of the starting model at $k=4$ (Figure~\ref{fig:pt_recipes}, Table~\ref{tab:pt_dd_recipes}). The dynamic ladder gives the highest average at $k=1$, raising it from 50.9 to 59.3, compared with 57.4 for the single rung and 55.6 for the static ladder. On AIME 2026, its score rises from 61.3 to 76.7. It also gives the highest average at $k=2$ (72.0), while at $k=3$ and $k=4$ the other recipes lead it by at most 1.1 points, comparable to the run-to-run variation. Gains also extend to loop counts that are not trained directly: the single rung trains only $k=1$, yet its average rises by 1.9 points at $k=2$ and 2.3 points at $k=3$. Mean output length grows by 7 to 15\% at $k=1$ and changes by $-1$ to $+9$\% at $k=4$.

The static ladder trails the single rung at $k=1$, likely because its frozen $k'=2$ teacher scores lower than the single rung's frozen $k'=4$ teacher (69.4 versus 74.0). In the dynamic ladder, the teacher improves alongside the student, with the $k=2$ average rising from 69.4 to 72.0 during training. Since the dynamic ladder trains for longer, this comparison does not isolate the effect of moving teachers at an equal training budget. We choose the dynamic ladder for \ourmodel because it achieves the highest averages at $k=1$ and $k=2$ while serving only one frozen teacher instead of three for the static ladder.

\paragraph{Comparison with an external teacher.}
We repeat the math probe with Nemotron~3.5 Super~\citep{nvidia2026nemotron35super} as teacher, a larger model that shares the student's tokenizer and chat format. The student quickly adopts the teacher's style. Within ten steps, the mean length of its training answers rises from 30k to 115k tokens, with 76\% reaching the 131,072-token limit. Its AIME 2026 score at $k=1$ falls from 61.3 to 11.3 and recovers only to 30.8 by step 38 (Table~\ref{tab:pt_external_teacher}). With the depth teacher on the same prompts, answers stay below 48k tokens on average, at most 1.6\% reach the limit, and AIME 2026 rises. An external teacher may still be needed to substantially improve $k=4$, which has no deeper teacher within the model, although it would bring this increase in answer length.

\subsubsection{Effect on the Full Evaluation Suite}
\label{sec:post_training_dd_generalization}

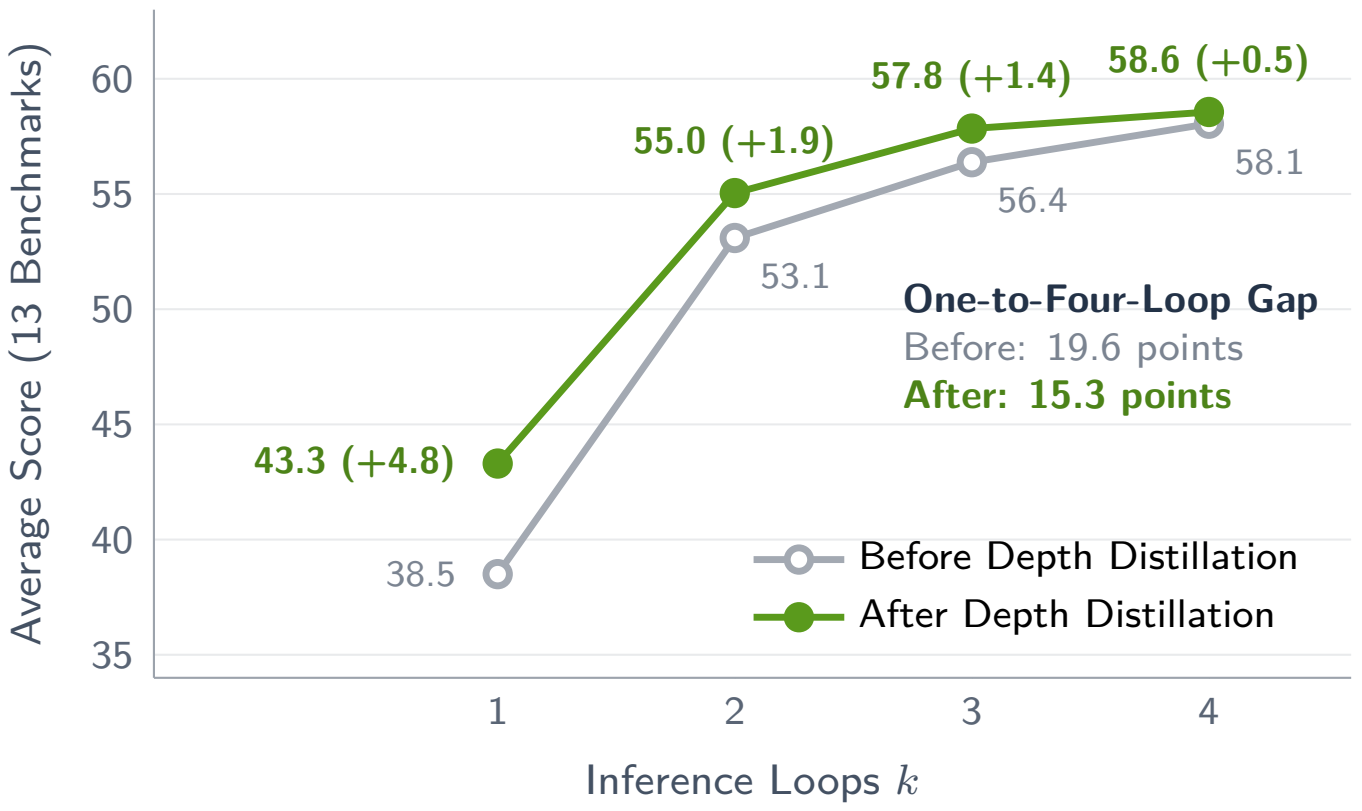
\begin{figure}[!t]
  \centering
\begin{tikzpicture}
\begin{axis}[pt axis, clip=false, width=9.5cm, height=6.0cm,
  xmin=-0.45, xmax=4.6, ymin=34, ymax=63, xtick={1,2,3,4}, ytick={35,40,...,60},
  xlabel={Inference Loops $k$}, ylabel={Average Score (13 Benchmarks)},
  legend style={at={(0.98,0.03)}, anchor=south east}]
\addplot[ptBefore, mark=*, mark options={fill=white}] coordinates {(1,38.50) (2,53.09) (3,56.38) (4,58.05)};
\addlegendentry{Before Depth Distillation}
\addplot[ptAfter, mark=*] coordinates {(1,43.30) (2,55.04) (3,57.84) (4,58.56)};
\addlegendentry{After Depth Distillation}
\foreach \k/\b/\a/\bl/\al/\d in {2/53.09/55.04/53.1/55.0/1.9, 3/56.38/57.84/56.4/57.8/1.4, 4/58.05/58.56/58.1/58.6/0.5} {
  \edef\tmp{\noexpand\node[anchor=south, yshift=2pt, text=ptAfter!85!black,
      font=\noexpand\sffamily\noexpand\bfseries\noexpand\fontsize{7}{8.4}\noexpand\selectfont]
      at (axis cs:\k,\a) {\al\ (+\d)};
    \noexpand\node[anchor=north west, yshift=-1pt, xshift=1pt, text=doryInk!60,
      font=\noexpand\sffamily\noexpand\fontsize{7}{8.4}\noexpand\selectfont]
      at (axis cs:\k,\b) {\bl};}\tmp}
\node[anchor=east, xshift=-4pt, text=ptAfter!85!black, font=\sffamily\bfseries\fontsize{7}{8.4}\selectfont]
  at (axis cs:1,43.30) {43.3 (+4.8)};
\node[anchor=east, xshift=-4pt, text=doryInk!60, font=\sffamily\fontsize{7}{8.4}\selectfont]
  at (axis cs:1,38.50) {38.5};
\node[anchor=south east, align=left, font=\sffamily\fontsize{7.5}{9}\selectfont, text=doryInk]
  at (axis cs:4.55,44.5) {\textbf{One-to-Four-Loop Gap}\\
   \textcolor{doryInk!60}{Before: 19.6 points}\\
   \textcolor{ptAfter!85!black}{\textbf{After: 15.3 points}}};
\end{axis}
\end{tikzpicture}
  \caption{Average over 13 benchmarks before and after depth distillation with the dynamic ladder. GDPval enters the average as $(\mathrm{Elo}-500)/20$.}
  \label{fig:pt_dd_average}
\end{figure}

\begin{figure}[!tb]
  \centering
\begin{tikzpicture}[dory, /pgf/number format/assume math mode=true, y=-1cm, font=\sffamily\fontsize{7.5}{9}\selectfont]
\def\sw{1.50}   
\def\dw{1.24}   
\def\cw{2.83}   
\def\ch{0.46}\def\scale{15}  
\def\hrowfont{\sffamily\fontsize{7.5}{9}\selectfont}  
\colorlet{ptGain}{doryGate}\colorlet{ptDrop}{doryAttn}\colorlet{ptNeutral}{white}
\newcommand{\hcell}[5]{%
  \node[font=\hrowfont] at ({#1*\cw+\sw/2},#2) {#3\,$\to$\,#4};
  \pgfmathsetmacro{\shade}{min(100,abs(#5)/\scale*100)}%
  \pgfmathsetmacro{\isneg}{#5<0 ? 1 : 0}%
  \ifdim\isneg pt=1pt \colorlet{cellc}{ptDrop!\shade!ptNeutral}\else\colorlet{cellc}{ptGain!\shade!ptNeutral}\fi
  \fill[cellc] ({#1*\cw+\sw+0.03},{#2-\ch/2+0.02}) rectangle ({#1*\cw+\sw+\dw-0.03},{#2+\ch/2-0.02});
  \pgfmathsetmacro{\strong}{abs(#5)>9 ? 1 : 0}%
  \pgfmathsetmacro{\absv}{abs(#5)}%
  \ifdim\isneg pt=1pt \def\hsign{$-$}\else\def\hsign{+}\fi
  \ifdim\strong pt=1pt
    \node[text=white, font=\sffamily\bfseries\fontsize{7.5}{9}\selectfont] at ({#1*\cw+\sw+\dw/2},#2) {\hsign\pgfmathprintnumber[fixed,fixed zerofill,precision=1]{\absv}\%};
  \else
    \node[font=\hrowfont] at ({#1*\cw+\sw+\dw/2},#2) {\hsign\pgfmathprintnumber[fixed,fixed zerofill,precision=1]{\absv}\%};
  \fi}
\def\hsplit#1#2#3/#4/#5\relax{\hcell{#1}{#2}{#3}{#4}{#5}}
\newcommand{\hrow}[6]{%
  \node[anchor=east, font=\hrowfont] at (-0.15,#1) {#2};
  \hsplit{0}{#1}#3\relax\hsplit{1}{#1}#4\relax\hsplit{2}{#1}#5\relax\hsplit{3}{#1}#6\relax}
\newcommand{\group}[2]{\node[anchor=west, text=doryInk!60, font=\sffamily\bfseries\itshape\fontsize{7.5}{9}\selectfont] at (-3.6,#1) {#2};}
\foreach \lab [count=\c from 0] in {$k=1$,$k=2$,$k=3$,$k=4$} {
  \node[font=\sffamily\bfseries\fontsize{7.5}{9}\selectfont] at ({\c*\cw+(\sw+\dw)/2},-0.66) {\lab};
  \node[anchor=base, text=doryInk!60, font=\sffamily\fontsize{6.5}{8}\selectfont] at ({\c*\cw+\sw/2},-0.24) {before\,$\to$\,after};
  \node[anchor=base, text=doryInk!60, font=\sffamily\fontsize{6.5}{8}\selectfont] at ({\c*\cw+\sw+\dw/2},-0.24) {\% change};
}
\group{0.1}{Math}
\hrow{0.55}{AIME 2025}{59.2/74.8/26.4}{88.2/91.4/3.6}{90.9/93.2/2.5}{94.1/94.6/0.5}
\hrow{1.01}{AIME 2026}{59.9/72.8/21.5}{88.4/89.6/1.4}{91.2/91.4/0.2}{92.5/93.4/1.0}
\hrow{1.47}{IMO-AnswerBench}{45.9/59.2/29.0}{72.8/76.6/5.2}{77.8/81.4/4.6}{80.5/82.8/2.9}
\group{2.03}{Code}
\hrow{2.48}{LiveCodeBench v6}{54.3/57.8/6.4}{70.9/72.8/2.7}{74.8/76.0/1.6}{76.6/77.4/1.0}
\hrow{2.94}{SciCode}{19.2/20.3/5.7}{29.7/32.4/9.1}{34.0/35.2/3.5}{35.2/35.2/0.0}
\hrow{3.40}{SWE-bench Verified}{41.1/47.1/14.6}{58.4/61.5/5.3}{63.9/64.1/0.3}{63.8/65.5/2.7}
\group{3.96}{Agentic}
\hrow{4.41}{Terminal-Bench 2.1}{11.1/14.5/30.6}{22.3/25.8/15.7}{26.4/30.8/16.7}{29.3/30.1/2.7}
\hrow{4.87}{$\tau^3$-Bench Banking}{11.1/10.7/-3.6}{16.1/18.4/14.3}{18.2/20.0/9.9}{20.2/19.7/-2.5}
\group{5.43}{Knowledge, Long Context, Instruction Following}
\hrow{5.88}{GPQA Diamond}{62.2/65.7/5.6}{71.0/72.5/2.1}{73.6/74.6/1.4}{74.2/75.6/1.9}
\hrow{6.34}{HLE}{7.0/8.5/21.4}{11.5/13.7/19.1}{13.5/15.7/16.3}{14.9/15.8/6.0}
\hrow{6.80}{AA-LCR}{55.4/57.0/2.9}{67.4/69.2/2.7}{70.6/72.2/2.3}{72.1/73.0/1.2}
\hrow{7.26}{IFBench}{68.2/67.0/-1.8}{75.4/72.7/-3.6}{76.8/75.3/-2.0}{76.7/76.0/-0.9}
\hrow{7.95}{GDPval (Elo)}{619/651/5.2}{862/878/1.9}{924/941/1.8}{992/943/-4.9}
{\def\hrowfont{\sffamily\bfseries\fontsize{7.5}{9}\selectfont}%
\hrow{8.64}{Average (13 benchmarks)}{38.5/43.3/12.5}{53.1/55.0/3.6}{56.4/57.8/2.5}{58.1/58.6/0.9}}
\begin{scope}[shift={(4*\cw+0.25,1.2)}]
  \foreach \i in {0,...,59} {
    \pgfmathsetmacro{\val}{\scale-2*\scale*(\i+0.5)/60}
    \pgfmathsetmacro{\shade}{abs(\val)/\scale*100}
    \pgfmathsetmacro{\isneg}{\val<0 ? 1 : 0}
    \ifdim\isneg pt=1pt \colorlet{barc}{ptDrop!\shade!ptNeutral}\else\colorlet{barc}{ptGain!\shade!ptNeutral}\fi
    \fill[barc] (0,{\i*0.08}) rectangle (0.25,{(\i+1)*0.08+0.004});
  }
  \draw[doryInk!30, line width=.3pt] (0,0) rectangle (0.25,4.8);
  \foreach \t/\yy in {$\geq$+15/0, +10/0.8, +5/1.6, 0/2.4, $-$5/3.2, $-$10/4.0, $\leq$$-$15/4.8}
    \node[anchor=west, text=doryInk!60] at (0.3,\yy) {\t};
  \node[anchor=south west, inner xsep=0pt, text=doryInk!60] at (0,-0.42) {\% change};
\end{scope}
\end{tikzpicture}
  \caption{Scores before and after depth distillation with the dynamic ladder, trained on math and code prompts only, and their relative change in percent, for each benchmark and loop count. GDPval is an Elo rating and enters the average as $(\mathrm{Elo}-500)/20$.}
  \label{fig:pt_dd_heatmap}
\end{figure}
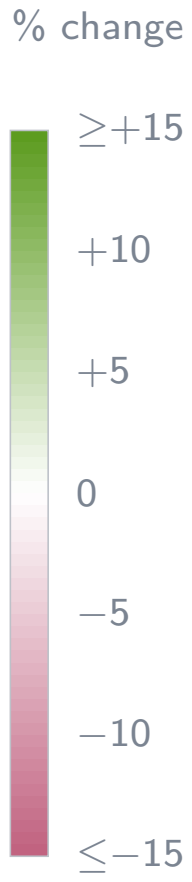

We selected the recipe and its checkpoint using only the five recipe-selection benchmarks. We now evaluate the starting model and \ourmodel on the full suite of 13 benchmarks of Section~\ref{sec:post_training_evaluation} to assess how well the gains extend to other domains (Figures~\ref{fig:pt_dd_average} and~\ref{fig:pt_dd_heatmap}). This evaluation samples a different number of responses per problem than that of the recipes (Appendices~\ref{appendix:eval_settings} and~\ref{appendix:pt_dd_recipes}), so scores on shared benchmarks such as AIME differ slightly between the two.

Depth distillation raises the 13-benchmark average at every loop count, by 4.8 points at $k=1$, 1.9 at $k=2$, 1.4 at $k=3$, and 0.5 at $k=4$, a loop count never trained as a student, and narrows the gap between one and four loops from 19.6 to 15.3 points.

Figure~\ref{fig:pt_dd_heatmap} breaks the change down by benchmark. The math and code gains carry over, with AIME 2025, AIME 2026, and IMO-AnswerBench rising by 12.9 to 15.6 points at $k=1$, and SWE-bench Verified gains at every loop count. Other domains also improve: Terminal-Bench 2.1, which the tool-use probe did not move, GPQA Diamond, HLE, and AA-LCR gain at every loop count. $\tau^3$-Bench Banking and GDPval improve at $k=2$ and $k=3$ but decline at $k=4$, and $\tau^3$-Bench Banking also dips slightly at $k=1$. Instruction following is the one consistent cost: IFBench drops by 0.7 to 2.7 points across loop counts.

\FloatBarrier 

\subsection{Evaluation}
\label{sec:post_training_evaluation}

\begin{table}[t]
  \centering
  \small
  \setlength{\tabcolsep}{4pt}
  \renewcommand{\arraystretch}{1.15}
  \newcolumntype{D}{>{\columncolor{doryHin!7}}c}
  \resizebox{\textwidth}{!}{%
  \begin{tabular}{l|DDDD|ccccc}
    \toprule
    \multirow{2}{*}{\textbf{Benchmark}} & \multicolumn{4}{>{\columncolor{doryHin!7}}c|}{\textbf{\ourmodel 4B}} &
    \multirow{2}{*}{\makecell{\textbf{Qwen3.5}\\\textbf{4B}}} & \multirow{2}{*}{\makecell{\textbf{Qwen3.5}\\\textbf{9B}}} & \multirow{2}{*}{\makecell{\textbf{Gemma~4}\\\textbf{12B}}} & \multirow{2}{*}{\makecell{\textbf{Gemma~4}\\\textbf{26B-A4B}}} & \multirow{2}{*}{\makecell{\textbf{Qwen3.6}\\\textbf{35B-A3B}}} \\
    \cmidrule(lr){2-5}
    & \textbf{$k=1$} & \textbf{$k=2$} & \textbf{$k=3$} & \textbf{$k=4$} & & & & & \\
    \midrule
    \rowcolor{black!5}
    \multicolumn{10}{l}{\textbf{Agentic}} \\
    GDPval-AA v2 (Elo) & 651 & 878 & 941 & \underline{943} & 424 & 546 & 657 & 752 & \textbf{987} \\
    $\tau^3$-Bench Banking & 10.7 & 18.4 & \textbf{20.0} & \underline{19.7} & 5.0 & 7.2 & 8.6 & 13.7 & 9.5 \\
    Terminal-Bench 2.1 & 14.5 & 25.8 & 30.8 & 30.1 & 14.9 & 24.2 & 24.6 & \underline{35.1} & \textbf{43.4} \\
    \addlinespace[4pt]
    \rowcolor{black!5}
    \multicolumn{10}{l}{\textbf{Knowledge}} \\
    HLE & 8.5 & 13.7 & 15.7 & 15.8 & 11.3 & 15.4 & 13.7 & \underline{17.8} & \textbf{19.2} \\
    GPQA Diamond & 65.7 & 72.5 & 74.6 & 75.6 & 77.7 & \underline{80.9} & 73.4 & 80.4 & \textbf{85.4} \\
    \addlinespace[4pt]
    \rowcolor{black!5}
    \multicolumn{10}{l}{\textbf{Math}} \\
    AIME 2025 & 74.8 & 91.4 & \underline{93.2} & \textbf{94.6} & 78.3 & 86.4 & 80.7 & 88.5 & 92.0 \\
    AIME 2026 & 72.8 & 89.6 & 91.4 & \textbf{93.4} & 80.9 & 86.5 & 82.3 & 87.0 & \underline{92.1} \\
    IMO-AnswerBench & 59.2 & 76.6 & \underline{81.4} & \textbf{82.8} & 65.5 & 70.7 & 65.6 & 76.0 & 80.4 \\
    \addlinespace[4pt]
    \rowcolor{black!5}
    \multicolumn{10}{l}{\textbf{Coding}} \\
    SciCode & 20.3 & 32.4 & 35.2 & 35.2 & 25.8 & 28.2 & \underline{37.9} & \textbf{40.3} & 37.2 \\
    LiveCodeBench v6 & 57.8 & 72.8 & 76.0 & 77.4 & 56.7 & 66.5 & 76.2 & \textbf{79.9} & \underline{79.3} \\
    SWE-bench Verified & 47.1 & 61.5 & 64.1 & \underline{65.5} & 54.7 & 61.0 & 47.3 & 57.5 & \textbf{69.9} \\
    \addlinespace[4pt]
    \rowcolor{black!5}
    \multicolumn{10}{l}{\textbf{Instruction Following}} \\
    IFBench & 67.0 & 72.7 & 75.3 & \underline{76.0} & 53.8 & 58.9 & 73.4 & \textbf{77.9} & 57.4 \\
    \addlinespace[4pt]
    \rowcolor{black!5}
    \multicolumn{10}{l}{\textbf{Long Context}} \\
    AA-LCR & 57.0 & 69.2 & \underline{72.2} & \textbf{73.0} & 64.7 & 68.4 & 58.9 & 64.6 & 68.5 \\
    \addlinespace[4pt]
    \midrule
    \textbf{Average} & 43.3 & 55.0 & 57.8 & \textbf{58.6} & 45.0 & 50.5 & 50.0 & 56.3 & \underline{58.4} \\
    \bottomrule
  \end{tabular}%
  }
  \caption{\ourmodel at inference loop counts $k=1,\ldots,4$ compared with open models of similar and larger size. GDPval-AA v2 is reported in Elo and all other benchmarks in percent. The average includes GDPval-AA v2 normalized as $(\mathrm{Elo}-500)/20$. In each row, bold marks the best score and underline the second best.}
  \label{tab:pt_main_results}
\end{table}

We evaluate the final \ourmodel checkpoint at $k=1,\ldots,4$ against open models of similar and larger size on benchmarks spanning agentic capabilities, coding, reasoning and knowledge, math, instruction following, and long-context understanding (Table~\ref{tab:pt_main_results}). For coding and agentic capabilities, we use SWE-bench Verified~\citep{jimenez2023swe,chowdhury2024swebenchverified} for software engineering agents, Terminal-Bench 2.1~\citep{merrill2026terminal} for terminal-based task execution, GDPval-AA v2~\citep{patwardhan2025gdpval} for economically valuable workplace tasks, $\tau^3$-Bench Banking~\citep{barres2025tau} for conversational tool use in banking, and SciCode~\citep{tian2024scicoderesearchcodingbenchmark} and LiveCodeBench v6~\citep{jain2024livecodebench} for scientific and competitive coding. We evaluate expert-level knowledge and reasoning with GPQA Diamond~\citep{rein2023gpqa} and Humanity's Last Exam (HLE)~\citep{phan2025humanitysexam}, both without tools, and mathematical reasoning with AIME 2025, AIME 2026, and IMO-AnswerBench~\citep{luong2025towards}. We measure instruction following with IFBench~\citep{pyatkin2025generalizing} and long-context reasoning with AA-LCR~\citep{artificialanalysis2025lcr}.

Our evaluation follows a recipe similar to that of Nemotron~3.5 Super~\citep{nvidia2026nemotron35super}. Evaluation runs are orchestrated through NeMo Evaluator.\footnote{\url{https://github.com/NVIDIA-NeMo/Evaluator}} Most benchmarks use NeMo Gym,\footnote{\url{https://github.com/NVIDIA-NeMo/Gym}} while Terminal-Bench 2.1 and SWE-bench Verified run in Harbor\footnote{\url{https://github.com/harbor-framework/harbor}} sandboxes. For benchmarks with small task sets, we sample several independent responses per task to reduce sampling variability. All evaluations use a 262,144-token context and sample at temperature 1.0 with top-$p=0.95$, except on AA-LCR, which uses top-$p=1.0$. Appendix~\ref{appendix:evaluation_details} lists the metric, number of repeats, and generation limit of every benchmark. All models, including the baselines, are evaluated with the same protocol for each benchmark, including the harness, task configuration, and scoring procedure, with one run per setting. Scores may therefore differ from officially reported results but are directly comparable across the models we evaluate.

\subsubsection{Benchmark Results}
\label{sec:post_training_benchmark_results}
Increasing the number of loops at inference improves \ourmodel consistently, and at $k=4$ the 4B model achieves the highest average score among all evaluated models,\footnote{Checkpoints: Qwen3.5 4B (\url{https://huggingface.co/Qwen/Qwen3.5-4B}), Qwen3.5 9B (\url{https://huggingface.co/Qwen/Qwen3.5-9B}), Gemma~4 12B (\url{https://huggingface.co/google/gemma-4-12B-it}), Gemma~4 26B-A4B (\url{https://huggingface.co/google/gemma-4-26B-A4B-it}), and Qwen3.6 35B-A3B (\url{https://huggingface.co/Qwen/Qwen3.6-35B-A3B}).} including models with up to $9\times$ more total parameters. Table~\ref{tab:pt_main_results} reports the results on all 13 benchmarks, and Figure~\ref{fig:avg_score} shows the average score at each loop count. Section~\ref{sec:post_training_dd_generalization} shows how depth distillation changed these scores. The average rises from 43.3 at $k=1$ to 55.0, 57.8, and 58.6 at $k=2$, $3$, and $4$, and every benchmark improves from $k=1$ to $k=4$. Most of this gain comes from the second loop, which adds 11.7 of the total 15.3-point gain, while the third and fourth loops add 2.8 and 0.8 points. Each additional loop moves \ourmodel past a larger model. At $k=1$, its average is slightly below that of Qwen3.5 4B (43.3 versus 45.0). At $k=2$, it surpasses Qwen3.5 9B and Gemma~4 12B, at $k=3$ Gemma~4 26B-A4B, and at $k=4$ Qwen3.6 35B-A3B (58.6 versus 58.4). At $k=4$, \ourmodel also has the best score on all three math benchmarks, $\tau^3$-Bench Banking, and AA-LCR.

Looping yields the largest gains on math, coding, Terminal-Bench 2.1, and AA-LCR, where scores rise by about 15 to 24 points from $k=1$ to $k=4$. Gains on the knowledge-intensive benchmarks, GPQA Diamond and HLE, are smaller, 7 to 10 points. At $k=4$, \ourmodel exceeds Qwen3.5 4B on every benchmark except GPQA Diamond (75.6 versus 77.7). This suggests that additional loops help most on tasks that benefit from more computation, while knowledge-intensive tasks remain limited by the number of parameters, which looping does not increase.

\subsubsection{Token Efficiency}
\label{sec:post_training_token_efficiency}
Each additional loop increases the compute spent on every generated token, but it also reduces the number of tokens \ourmodel generates. Averaged over the 13 benchmarks, \ourmodel generates 34\%, 42\%, and 44\% fewer output tokens at $k=2$, $3$, and $4$ relative to $k=1$ (Figure~\ref{fig:output_tokens}), with reductions of about 50\% on math and agentic tasks. As with accuracy, most of the reduction comes from the second loop. With more loops, \ourmodel therefore reaches more accurate answers with shorter outputs.

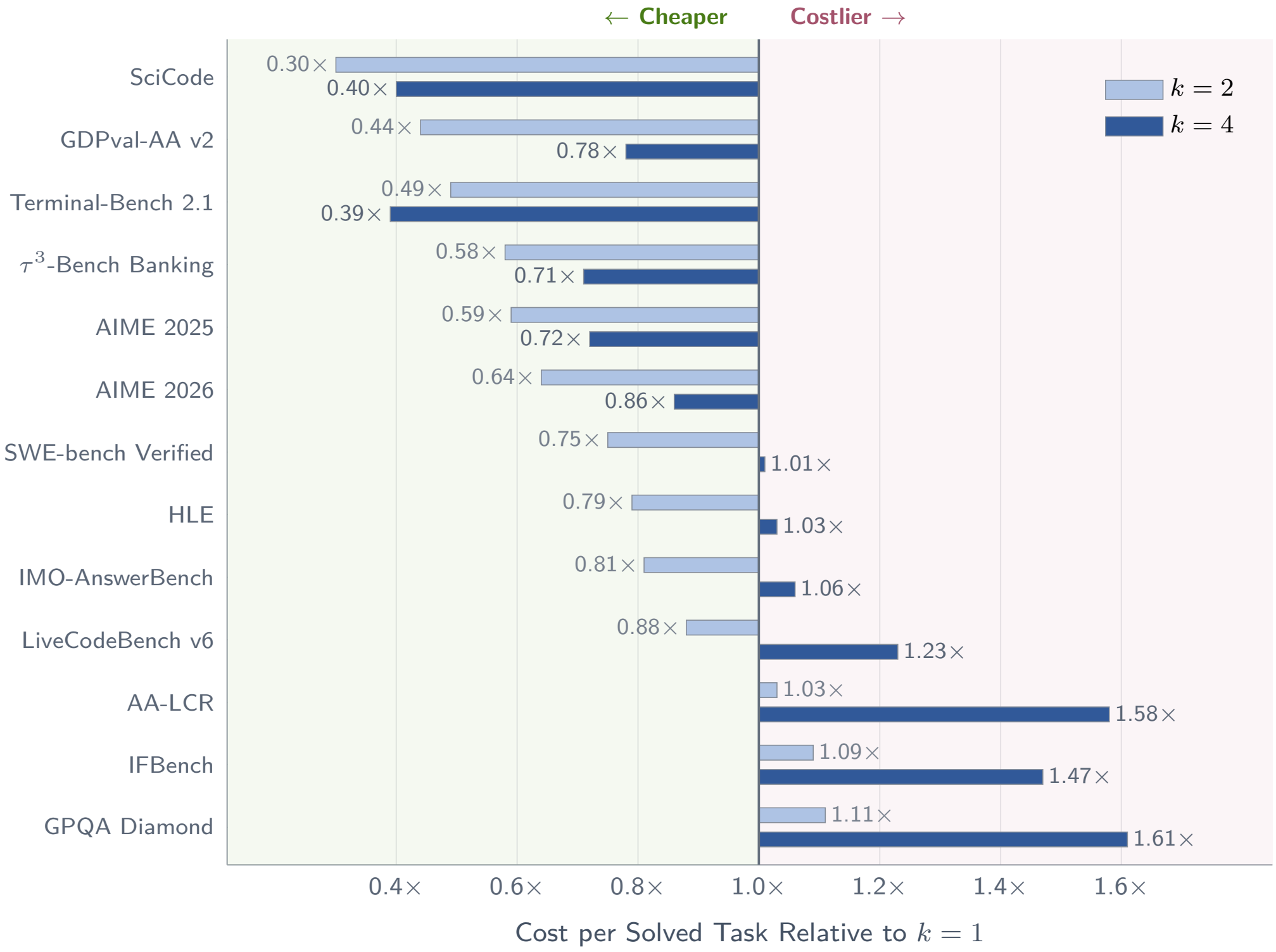
\begin{figure}[!htb]
  \centering
\begin{tikzpicture}
\tikzset{pt k4 label/.style={font=\sffamily\fontsize{6.8}{8}\selectfont, text=doryInk!75, inner sep=1.5pt, yshift=-3.6pt}, pt k2 label/.style={font=\sffamily\fontsize{6.8}{8}\selectfont, text=doryInk!62, inner sep=1.5pt, yshift=3.6pt}}
\begin{axis}[pt axis,
   width=12.5cm, height=10.2cm, xbar, bar width=4.4pt, clip=false,
  xmin=-0.88, xmax=0.85, xtick={-0.6,-0.4,-0.2,0,0.2,0.4,0.6},
  xticklabels={0.4$\times$,0.6$\times$,0.8$\times$,1.0$\times$,1.2$\times$,1.4$\times$,1.6$\times$},
  ymin=0.4, ymax=13.6, ytick={1,...,13}, ymajorgrids=false, xmajorgrids=true,
  yticklabels={GPQA Diamond,IFBench,AA-LCR,LiveCodeBench v6,IMO-AnswerBench,HLE,SWE-bench Verified,AIME 2026,AIME 2025,$\tau^3$-Bench Banking,Terminal-Bench 2.1,GDPval-AA v2,SciCode},
  y tick label style={font=\sffamily\fontsize{7}{8.4}\selectfont},
  xlabel={Cost per Solved Task Relative to $k=1$},
  legend style={at={(0.98,0.97)}, anchor=north east},
  reverse legend, area legend,
  every axis plot/.append style={line width=.3pt, draw=doryInk!55}]
\fill[doryGate, opacity=.06] (axis cs:-0.88,0.4) rectangle (axis cs:0,13.6);
\fill[doryAttn, opacity=.06] (axis cs:0,0.4) rectangle (axis cs:0.85,13.6);
\node[anchor=base east, font=\sffamily\bfseries\fontsize{7}{8.4}\selectfont, text=doryGate!80!black]
  at (axis cs:-0.03,13.85) {$\leftarrow$ Cheaper};
\node[anchor=base west, font=\sffamily\bfseries\fontsize{7}{8.4}\selectfont, text=doryAttn!85!black]
  at (axis cs:0.03,13.85) {Costlier $\rightarrow$};
\addplot[fill=ptK4, bar shift=-3.6pt] coordinates {(0.61,1) (0.47,2) (0.58,3) (0.23,4) (0.06,5) (0.03,6) (0.01,7) (-0.14,8) (-0.28,9) (-0.29,10) (-0.61,11) (-0.22,12) (-0.60,13)};
\addlegendentry{$k=4$}
\addplot[fill=ptK2, bar shift=3.6pt] coordinates {(0.11,1) (0.09,2) (0.03,3) (-0.12,4) (-0.19,5) (-0.21,6) (-0.25,7)
  (-0.36,8) (-0.41,9) (-0.42,10) (-0.51,11) (-0.56,12) (-0.70,13)};
\addlegendentry{$k=2$}
\node[pt k4 label, anchor=west] at (axis cs:0.61,1) {1.61$\times$};
\node[pt k4 label, anchor=west] at (axis cs:0.47,2) {1.47$\times$};
\node[pt k4 label, anchor=west] at (axis cs:0.58,3) {1.58$\times$};
\node[pt k4 label, anchor=west] at (axis cs:0.23,4) {1.23$\times$};
\node[pt k4 label, anchor=west] at (axis cs:0.06,5) {1.06$\times$};
\node[pt k4 label, anchor=west] at (axis cs:0.03,6) {1.03$\times$};
\node[pt k4 label, anchor=west] at (axis cs:0.01,7) {1.01$\times$};
\node[pt k4 label, anchor=east] at (axis cs:-0.14,8) {0.86$\times$};
\node[pt k4 label, anchor=east] at (axis cs:-0.28,9) {0.72$\times$};
\node[pt k4 label, anchor=east] at (axis cs:-0.29,10) {0.71$\times$};
\node[pt k4 label, anchor=east] at (axis cs:-0.61,11) {0.39$\times$};
\node[pt k4 label, anchor=east] at (axis cs:-0.22,12) {0.78$\times$};
\node[pt k4 label, anchor=east] at (axis cs:-0.60,13) {0.40$\times$};
\node[pt k2 label, anchor=west] at (axis cs:0.11,1) {1.11$\times$};
\node[pt k2 label, anchor=west] at (axis cs:0.09,2) {1.09$\times$};
\node[pt k2 label, anchor=west] at (axis cs:0.03,3) {1.03$\times$};
\node[pt k2 label, anchor=east] at (axis cs:-0.12,4) {0.88$\times$};
\node[pt k2 label, anchor=east] at (axis cs:-0.19,5) {0.81$\times$};
\node[pt k2 label, anchor=east] at (axis cs:-0.21,6) {0.79$\times$};
\node[pt k2 label, anchor=east] at (axis cs:-0.25,7) {0.75$\times$};
\node[pt k2 label, anchor=east] at (axis cs:-0.36,8) {0.64$\times$};
\node[pt k2 label, anchor=east] at (axis cs:-0.41,9) {0.59$\times$};
\node[pt k2 label, anchor=east] at (axis cs:-0.42,10) {0.58$\times$};
\node[pt k2 label, anchor=east] at (axis cs:-0.51,11) {0.49$\times$};
\node[pt k2 label, anchor=east] at (axis cs:-0.56,12) {0.44$\times$};
\node[pt k2 label, anchor=east] at (axis cs:-0.70,13) {0.30$\times$};
\draw[doryInk!70, line width=.7pt] (axis cs:0,0.4) -- (axis cs:0,13.6);
\end{axis}
\end{tikzpicture}
  \caption{Cost per solved task of \ourmodel at $k=2$ and $k=4$, relative to $k=1$. Bars to the left of $1.0$ mean a lower cost than at one loop.}
  \label{fig:pt_cost_per_task}
\end{figure}

To see whether shorter outputs offset the extra compute per token, we estimate the cost per solved task: the generation cost of all attempts on a benchmark, including failed ones, divided by the number of attempts that pass in full, relative to $k=1$ (Figure~\ref{fig:pt_cost_per_task}). The cost of each attempt is computed from its output and prompt tokens and the per-token cost measured at each loop count (Appendix~\ref{appendix:cost_per_solved_task}). The metric thus weighs the higher per-token cost of looping against shorter outputs and more solved tasks. At $k=2$, the cost is lower than at $k=1$ on 10 of 13 benchmarks and drops by more than half on SciCode, GDPval-AA v2, and Terminal-Bench 2.1. At $k=4$, it is lower on six benchmarks, with the largest saving on Terminal-Bench 2.1 (61\%). Two loops therefore improve both accuracy and cost per solved task on most benchmarks, while four loops give the highest average accuracy.

\FloatBarrier

\section{Inference Optimization}
\label{sec:inference_optimization}

We explore two ways to improve inference efficiency in \ourmodel. Last-loop KV caching makes attention KV memory independent of loop count, while self-speculative decoding uses shallow drafting and deeper verification to accelerate generation. We evaluate these optimizations separately, using per-loop KV caches for self-speculative decoding.

\subsection{Last-Loop KV Caching}
\label{sec:inference_last_loop_kv}

With standard per-loop caching, each recurrent attention layer maintains a separate KV cache for every loop: a loop-$i$ query attends to earlier tokens' loop-$i$ keys and values. The recurrent block's KV memory therefore grows linearly with the loop count $k$, while the input and output blocks each retain one cache. Since three of \ourmodel's six attention layers lie in the recurrent block, per-loop caching at $k=4$ uses $2.5\times$ the attention KV memory of $k=1$.
Last-loop KV caching~\citep{ladhak2026elr,fishman2026dory} instead maintains a single cache per recurrent attention layer, overwriting its entries at each loop. After each forward step, the cache retains the final-loop keys and values. Queries attend to final-loop entries for previously cached tokens and current-loop entries for tokens processed in the same step. This keeps attention KV memory at its one-loop footprint for every $k$, without retraining, but exposes earlier-loop queries to final-loop keys and values rather than the same-loop entries used during training. GDP layers in the recurrent block still keep a separate state for each loop, but each state has a fixed size that does not grow with context length.

We compare both cache policies on the final post-trained checkpoint at $k=4$, with $k=1$ as a reference, where the policies coincide (Table~\ref{tab:inference_last_loop_kv}). Serving uses prefix caching and chunked prefill. Last-loop caching retains about 90\% of the average gain from one to four loops, with an average score change of $-1.4$ points relative to per-loop caching at $k=4$. Output lengths stay roughly the same as with per-loop caching. Last-loop caching therefore makes attention KV memory independent of loop count while retaining most of the gains from deeper execution.

\begin{table}[!htb]
  \centering
  \small
  \setlength{\tabcolsep}{8pt}
  \renewcommand{\arraystretch}{1.15}
  \begin{tabular}{l|cccc}
    \toprule
    \multirow{2}{*}{\textbf{Task}}
      & \multicolumn{2}{c}{\textbf{Per-loop}}
      & \textbf{Last-loop}
      & \multirow{2}{*}{\shortstack{\textbf{$\Delta$}\\[1pt]\textbf{Score}}} \\
    \cmidrule(lr){2-3}\cmidrule(lr){4-4}
      & \textbf{$k=1$} & \textbf{$k=4$} & \textbf{$k=4$} & \\
    \midrule
    \rowcolor{black!5}
    \multicolumn{5}{l}{\textbf{Agentic}} \\
    $\tau^3$-Bench Banking & 10.7 & 19.7 & 21.0 & $+1.3$ \\
    Terminal-Bench 2.1 & 14.5 & 30.1 & 30.3 & $+0.2$ \\
    \addlinespace[4pt]
    \rowcolor{black!5}
    \multicolumn{5}{l}{\textbf{Knowledge}} \\
    HLE & 8.5 & 15.8 & 13.9 & $-1.9$ \\
    GPQA Diamond & 65.7 & 75.6 & 75.3 & $-0.3$ \\
    \addlinespace[4pt]
    \rowcolor{black!5}
    \multicolumn{5}{l}{\textbf{Math}} \\
    AIME 2026 & 72.8 & 93.4 & 91.2 & $-2.2$ \\
    \addlinespace[4pt]
    \rowcolor{black!5}
    \multicolumn{5}{l}{\textbf{Coding}} \\
    SciCode & 20.3 & 35.2 & 33.2 & $-2.0$ \\
    LiveCodeBench v6 & 57.8 & 77.4 & 74.3 & $-3.1$ \\
    SWE-bench Verified & 47.1 & 65.5 & 65.2 & $-0.3$ \\
    \addlinespace[4pt]
    \rowcolor{black!5}
    \multicolumn{5}{l}{\textbf{Instruction Following}} \\
    IFBench & 67.0 & 76.0 & 76.5 & $+0.5$ \\
    \addlinespace[4pt]
    \rowcolor{black!5}
    \multicolumn{5}{l}{\textbf{Long Context}} \\
    AA-LCR & 57.0 & 73.0 & 67.3 & $-5.7$ \\
    \midrule
    \textbf{Average} & 42.1 & 56.2 & 54.8 & $-1.4$ \\
    \bottomrule
  \end{tabular}
  \caption{\ourmodel{} with per-loop and last-loop KV caches. $\Delta$ Score is last-loop minus per-loop at $k=4$.}
  \label{tab:inference_last_loop_kv}
\end{table}

\subsection{Self-Speculative Decoding}
\label{sec:inference_speculative_decoding}

\ourmodel{} uses its variable execution depth for self-speculative decoding, with the same checkpoint drafting at $k=1$ and verifying at $k=4$. The drafter proposes $n_d=4$ tokens autoregressively, which the verifier evaluates in parallel in a single forward pass. When sampling, rejection sampling uses the drafter's and verifier's probabilities to accept proposals and correct rejections, preserving the verifier's sampling distribution in exact arithmetic without a separate draft model.

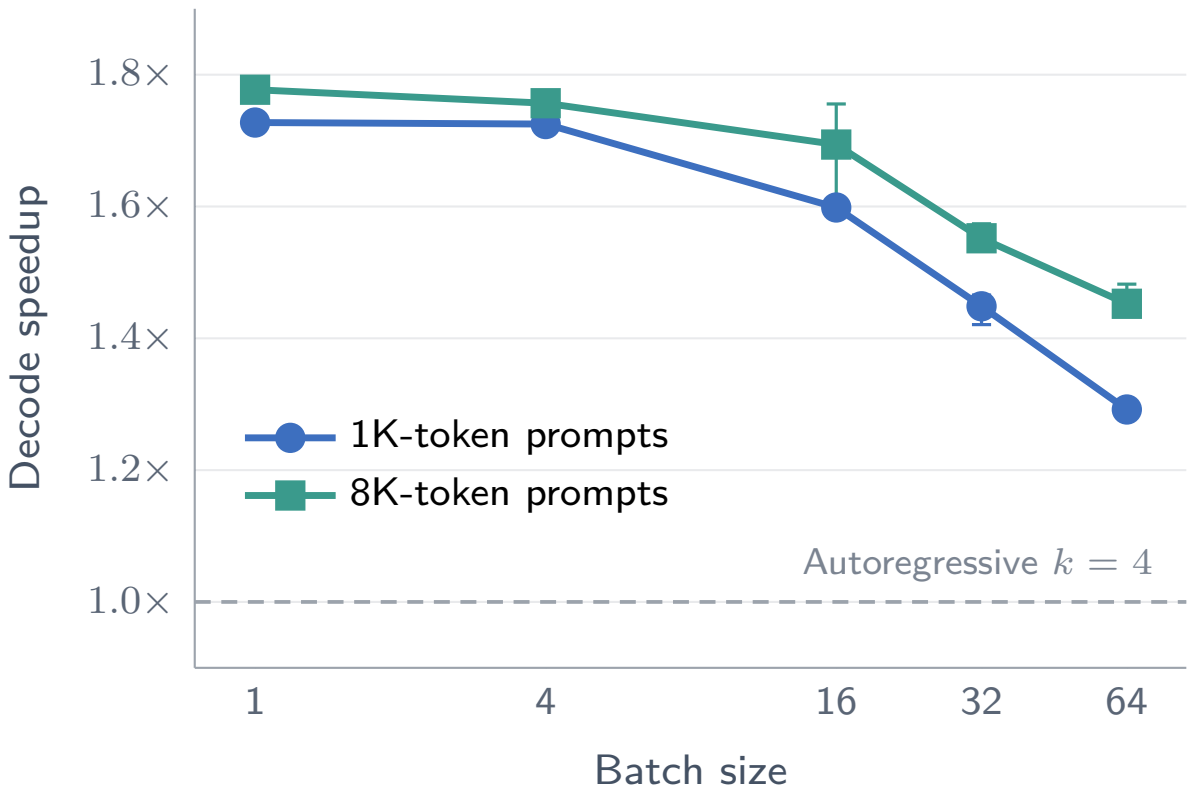
\begin{figure}[!htb]
  \centering
  \begin{tikzpicture}
\begin{axis}[pt axis, width=8.14cm, height=5.94cm,
  xmode=log, log basis x=2, xmin=0.75, xmax=85,
  xtick={1,4,16,32,64}, xticklabels={1,4,16,32,64},
  ymin=0.9, ymax=1.9, ytick={1.0,1.2,1.4,1.6,1.8},
  yticklabel style={/pgf/number format/fixed, /pgf/number format/fixed zerofill,
    /pgf/number format/precision=1},
  yticklabel={$\pgfmathprintnumber{\tick}\times$},
  xlabel={Batch size}, ylabel={Decode speedup},
  legend style={at={(0.03,0.2)}, anchor=south west},
  error bars/y dir=both, error bars/y explicit,
  error bars/error bar style={line width=.6pt},
  error bars/error mark options={rotate=90, mark size=1.8pt, line width=.6pt}]
\addplot[doryInk!45, line width=.7pt, dash pattern=on 3pt off 2pt, forget plot]
  coordinates {(0.75,1) (85,1)};
\node[anchor=south east, font=\sffamily\fontsize{7}{8.4}\selectfont, text=doryInk!60]
  at (axis cs:80,1) {Autoregressive $k=4$};
\addplot[doryHin, mark=*] coordinates {
  (1,1.7274)  += (0,0.0069) -= (0,0.0047)
  (4,1.7251)  += (0,0.0044) -= (0,0.0060)
  (16,1.5985) += (0,0.0055) -= (0,0.0049)
  (32,1.4486) += (0,0.0171) -= (0,0.0278)
  (64,1.2920) += (0,0.0071) -= (0,0.0036)
};
\addlegendentry{1K-token prompts}
\addplot[doryGDP, mark=square*] coordinates {
  (1,1.7772)  += (0,0.0022) -= (0,0.0035)
  (4,1.7567)  += (0,0.0027) -= (0,0.0030)
  (16,1.6940) += (0,0.0616) -= (0,0.0906)
  (32,1.5518) += (0,0.0220) -= (0,0.0124)
  (64,1.4524) += (0,0.0298) -= (0,0.0166)
};
\addlegendentry{8K-token prompts}
\end{axis}
\end{tikzpicture}
  \caption{Self-speculative decode throughput relative to autoregressive $k=4$, using $k=1$ drafting, $k=4$ verification, and four draft tokens. Throughput is measured over output positions 64--448 of 512-token generations. Points show geometric means across three paired repeats and error bars show repeat ranges.}
  \label{fig:inference_spec_decode_speedup}
\end{figure}

We measure steady-state decode throughput on the throughput split of SPEED-Bench~\citep{abramovich2026speedbench}, using 1,024- and 8,192-token prompts and 512 greedy output tokens per request (Figure~\ref{fig:inference_spec_decode_speedup}). We select $n_d=4$ from $n_d\in\{1,\dots,6\}$ by measured speedup on the benchmark's qualitative split at batch size one. At this setting, the verifier accepts 77\% of draft tokens and commits 4.09 tokens per verification step on average, including its own token. At batch size one, self-speculation achieves $1.73\times$ the decode throughput of autoregressive decoding at $k=4$ for 1K-token prompts and $1.78\times$ for 8K-token prompts. Gains decrease with batch size, reaching $1.29\times$ for 1K-token prompts and $1.45\times$ for 8K-token prompts at batch size 64.

\FloatBarrier 
\section{Conclusion}
\label{sec:conclusion}

We presented \ourmodel, a 4B-parameter looped hybrid language model that serves multiple inference compute budgets from a single checkpoint. Across 13 benchmarks, increasing the loop count from one to four raises its average score from 43.3 to 58.6, on par with models that have up to $9\times$ as many total parameters, while reducing output length by 44\%. Most of the accuracy gain comes from the second loop, which also lowers the estimated cost per solved task relative to one loop on 10 of the 13 benchmarks. The ability to vary the loop count also lets \ourmodel act as its own teacher during post-training and its own draft model during inference. Depth distillation, using only math and code prompts, improves the average score at every loop count, with the largest gain at one loop, from 38.5 to 43.3. Self-speculative decoding, drafting at one loop and verifying at four, reaches up to $1.78\times$ the decode throughput of standard four-loop decoding. Last-loop KV caching keeps attention KV memory at its one-loop size while retaining about 90\% of the average gain from one to four loops. Gains from looping are smaller on knowledge-intensive benchmarks (up to 10 points) than on math, coding, and long-context benchmarks (up to 24 points). Extending depth distillation beyond math and code and scaling this recipe to larger models are natural next steps.

\bibliography{references}
\bibliographystyle{references}

\appendix
\newpage
\section{Training Details}
\label{appendix:training_details}

\subsection{Post-Training Hyperparameters}
\label{appendix:pt_hparams}

\begin{table}[!ht]
  \centering
  \small
  \setlength{\tabcolsep}{5pt}
  \renewcommand{\arraystretch}{1.2}
  \begin{tabularx}{\textwidth}{>{\raggedright\arraybackslash}p{2.7cm}>{\raggedright\arraybackslash}X>{\raggedright\arraybackslash}X>{\raggedright\arraybackslash}X}
    \toprule
    & \textbf{SFT} & \textbf{RLVR} & \textbf{Depth distillation} \\
    \midrule
    Initialization & Long-context checkpoint & SFT checkpoint & RLVR checkpoint \\
    Data & Nemotron 3.5 Super text-only SFT blend & 23 environments, profiled prompts & 1,178 math and code problems \\
    Duration & 4 epochs & 200 steps & 128 steps (64 + 32 + 32, fresh optimizer state per segment), checkpoint at step 94 \\
    Sequence length & 262,144 (packed) & 65,536 (rollout context) & 131,072 (rollout context) \\
    Batch & 48 sequences & 384 prompts $\times$ 16 rollouts & 32 prompts $\times$ 4 answers \\
    Algorithm & Cross-entropy on assistant tokens & Asynchronous GRPO & On-policy distillation, IcePop ($0.2\le\rho_t\le5$) \\
    Optimizer & AdamW, $(0.9, 0.95)$ & Adam, $(0.9, 0.999)$ & Adam, $(0.9, 0.999)$ \\
    Learning rate & $2\times10^{-5}$, 50-step warmup, constant & $4\times10^{-6}$, constant & $4\times10^{-6}$, constant \\
    Weight decay & 0.1 & 0 & 0 \\
    Gradient clipping & 1.0 & 1.0 & 1.0 \\
    Sampling & n/a & Temperature 1.0, top-$p$ 1.0 & Temperature 1.0, top-$p$ 1.0 \\
    Loop schedule & Uniform over $k=1,\ldots,4$, 10\% one-loop override & Prompt quotas 4:1:1:1, difficulty-aware routing ($\alpha=0.3$) & Students $k=1,2,3$ (2:1:1), teachers $k'=k+1$ \\
    Reward or teacher & n/a & Verifiers, Qwen3-235B-A22B-Instruct-2507 judge & $\operatorname{sg}(\theta)$ at $k'=2,3$, $\theta_0$ at $k'=4$ \\
    \bottomrule
  \end{tabularx}
  \caption{Post-training hyperparameters of \ourmodel. All stages train in BF16. The depth-distillation column describes the dynamic ladder, the recipe used for \ourmodel. The single rung and the static ladder share its optimization settings.}
  \label{tab:pt_hparams}
\end{table}

\section{Evaluation Details}
\label{appendix:evaluation_details}

\subsection{Evaluation Settings}
\label{appendix:eval_settings}

All evaluations use a 262,144-token context and sample at temperature 1.0 with top-$p=0.95$, except AA-LCR, which uses top-$p=1.0$. Table~\ref{tab:eval_settings} lists the metric, number of repeats, and maximum output length per model response for each benchmark.

\begin{table}[!ht]
  \centering
  \small
  \setlength{\tabcolsep}{5pt}
  \renewcommand{\arraystretch}{1.15}
  \begin{tabular}{lllcc}
    \toprule
    \textbf{Category} & \textbf{Benchmark} & \textbf{Metric} & \textbf{Repeats $n$} & \textbf{Max output tokens} \\
    \midrule
    \multirow{3}{*}{Agentic}
      & GDPval-AA v2 & Elo & 1 & 65,536 \\
      & $\tau^3$-Bench Banking & Task success rate & 8 & 65,536 \\
      & Terminal-Bench 2.1 & Pass@1 & 8 & 65,536 \\
    \midrule
    \multirow{2}{*}{Knowledge}
      & HLE & Accuracy, no tools & 1 & 245,760 \\
      & GPQA Diamond & Accuracy, no tools & 8 & 245,760 \\
    \midrule
    \multirow{3}{*}{Math}
      & AIME 2025 & Pass@1 & 64 & 245,760 \\
      & AIME 2026 & Pass@1 & 64 & 245,760 \\
      & IMO-AnswerBench & Accuracy & 8 & 258,048 \\
    \midrule
    \multirow{3}{*}{Coding}
      & SciCode & Subtask accuracy & 8 & 245,760 \\
      & LiveCodeBench v6 & Pass@1 & 3 & 245,760 \\
      & SWE-bench Verified & Resolved rate & 3 & 65,536 \\
    \midrule
    \makecell[l]{Instruction\\following} & IFBench & \makecell[l]{Instruction-level\\strict accuracy} & 8 & 245,760 \\
    \midrule
    Long context & AA-LCR & Judge accuracy & 16 & 131,072 \\
    \bottomrule
  \end{tabular}
  \caption{Evaluation settings for the post-trained benchmarks. Max output tokens denotes the generation limit per model response. For agentic benchmarks, this limit applies separately to each model turn rather than to the entire trajectory. Repeats $n$ denotes the number of sampled responses per task for non-agentic benchmarks and independent trajectories per task for agentic benchmarks. Results are aggregated using each benchmark's reported metric.}
  \label{tab:eval_settings}
\end{table}

\subsection{Cost per Solved Task}
\label{appendix:cost_per_solved_task}

Cost per solved task (Section~\ref{sec:post_training_token_efficiency}) estimates how much generation compute \ourmodel spends per task it solves at each loop count. At each loop count $k$, we measure the time $t^{\mathrm{out}}_k$ to generate an output token at 64 concurrent requests and the time $t^{\mathrm{in}}_k$ to process a prompt token on a single 64K-token prompt. The ratio of these times to their values at $k=1$ stays about the same from 1 to 128 concurrent requests, so the estimate does not depend on the batch size used for the measurement.

For each benchmark and loop count, we sum over all evaluation attempts, that is, every repeat of every task in Table~\ref{tab:eval_settings}, and define
\begin{equation}
  C_k = \frac{\ell^{\mathrm{out}}_k\, t^{\mathrm{out}}_k + \ell^{\mathrm{in}}_k\, t^{\mathrm{in}}_k}{S_k},
  \label{eq:cost_per_solved_task}
\end{equation}
where $\ell^{\mathrm{out}}_k$ and $\ell^{\mathrm{in}}_k$ are the total output and prompt tokens of all attempts, and $S_k$ is the number of attempts that pass in full. Failed attempts therefore add to the cost without adding solved tasks. Agentic benchmarks are served with prefix caching, so each turn counts only the prompt tokens it adds to the context. An attempt passes in full if it solves the whole problem on SciCode, satisfies every instruction on IFBench, and wins against the reference on GDPval-AA v2. On the other benchmarks, an attempt passes if it is scored as correct under the metric in Table~\ref{tab:eval_settings}. For SciCode and IFBench, this criterion is stricter than the reported metric, which gives partial credit for solved subtasks and satisfied instructions. We report $C_k/C_1$.

Because every loop count runs the same attempts, the ratio factors simply when output tokens dominate the cost:
\begin{equation}
  \frac{C_k}{C_1} \approx \frac{t^{\mathrm{out}}_k}{t^{\mathrm{out}}_1}\cdot\frac{\ell^{\mathrm{out}}_k}{\ell^{\mathrm{out}}_1}\cdot\frac{S_1}{S_k}.
  \label{eq:cost_ratio}
\end{equation}
The first factor is the higher per-token cost of looping and exceeds 1 for $k>1$. The second and third factors fall below 1 when looping shortens outputs and solves more tasks. A benchmark becomes cheaper per solved task at $k$ loops when these two effects outweigh the per-token cost. When prompts are long relative to outputs, as on AA-LCR, the prompt term in Equation~\ref{eq:cost_per_solved_task} also contributes, and shorter outputs save proportionally less.

\clearpage
\section{Depth Distillation Results}
\label{appendix:dd_results}

This appendix lists the full scores behind the depth-distillation results of Section~\ref{sec:post_training_depth_distillation}, in the order they appear there.

\subsection{Domain Probes}
\label{appendix:pt_dd_probes}

Table~\ref{tab:pt_probe_prompts} lists the prompt pools of the domain probes of Section~\ref{sec:post_training_dd_probes}. Their scores are in Table~\ref{tab:pt_probe_results} of that section. The science pool is filtered from about 3,300 questions: we sample four responses per question at $k=1$ and four at $k=4$ with the starting model, and keep the questions that $k=4$ answers correctly at least once and $k=1$ answers correctly in fewer than four samples. The training prompts of the recipes (Section~\ref{sec:post_training_dd_recipes}) are filtered by the same criterion.

\begin{table}[H]
  \centering
  \small
  \setlength{\tabcolsep}{6pt}
  \renewcommand{\arraystretch}{1.15}
  \begin{tabular}{lrp{0.62\linewidth}}
    \toprule
    \textbf{Probe} & \textbf{Prompts} & \textbf{Composition} \\
    \midrule
    Math & 799 & 481 problems with a checkable final answer and 318 free-form questions graded for answer equivalence \\
    Science QA & 1,530 & Free-form physics, chemistry, and biology questions, filtered from about 3,300 \\
    Code & 413 & 227 competitive programming, 43 code generation, and 143 scientific computing problems \\
    Tool use & 636 & Tool calling, multi-turn tool use, finance, and workplace tasks \\
    \bottomrule
  \end{tabular}
  \caption{Prompt pools of the domain probes, each drawn from one domain of the text-only phase-1 MOPD prompt blend of Nemotron~3.5 Super.}
  \label{tab:pt_probe_prompts}
\end{table}

\paragraph{Math probe with an adjacent teacher.}
An additional math probe uses the starting model frozen at $k'=2$ as teacher, to test whether an adjacent loop count suffices as teacher. Table~\ref{tab:pt_probe_k2} compares it with the $k'=4$ math probe. The $k'=2$ teacher gives similar gains on AIME 2026 and GPQA Diamond. AIME 2025 and IMO-AnswerBench were evaluated only for the $k'=2$ probe. We added these two benchmarks after the probes had finished, whereas AIME 2026 was the benchmark we monitored while the probes trained. A near-duplicate search finds no AIME 2025 or AIME 2026 problem among the training prompts, but finds 4 of the 400 IMO-AnswerBench problems.

\begin{table}[H]
  \centering
  \small
  \setlength{\tabcolsep}{5pt}
  \renewcommand{\arraystretch}{1.15}
  \begin{tabular}{llrrr}
    \toprule
    \textbf{Teacher} & \textbf{Benchmark} & \textbf{Starting model} & \textbf{Best checkpoint} & \textbf{Change} \\
    \midrule
    \multirow{2}{*}{$k'=4$} & AIME 2026 & 61.3 & 72.1 & $+10.8$ \\
      & GPQA Diamond & 61.7 & 64.2 & $+2.5$ \\
    \midrule
    \multirow{4}{*}{$k'=2$} & AIME 2026 & 61.3 & 73.8 & $+12.5$ \\
      & AIME 2025 & 58.4 & 70.4 & $+12.0$ \\
      & IMO-AnswerBench & 45.3 & 58.0 & $+12.7$ \\
      & GPQA Diamond & 61.7 & 64.8 & $+3.1$ \\
    \bottomrule
  \end{tabular}
  \caption{Math probe at $k=1$ with the starting model frozen at $k'=4$ or at $k'=2$ as teacher.}
  \label{tab:pt_probe_k2}
\end{table}

\clearpage
\subsection{Training Recipes}
\label{appendix:pt_dd_recipes}

Table~\ref{tab:pt_dd_recipes} lists the scores of the three depth-distillation recipes of Section~\ref{sec:post_training_dd_recipes}. All evaluations use a 262,144-token context, temperature 1.0, and top-$p=0.95$, and report pass@1 averaged over several samples per problem: 8 on AIME 2026 (30 problems), 32 on AIME 2025 (30 problems; 256 for the starting model at $k=1$), 5 on GPQA Diamond (198 questions), 9 on LiveCodeBench v6 (454 problems), and 4 on SciCode (65 problems, scored per sub-problem).

\begin{table}[H]
  \centering
  \small
  \setlength{\tabcolsep}{5pt}
  \renewcommand{\arraystretch}{1.1}
  \resizebox{\textwidth}{!}{%
  \begin{tabular}{lc|ccccc|cc}
    \toprule
    \textbf{Model} & \textbf{$k$} & \textbf{AIME 2026} & \textbf{AIME 2025} & \textbf{GPQA Diamond} & \textbf{LiveCodeBench v6} & \textbf{SciCode} & \textbf{Average} & \textbf{Output tokens} \\
    \midrule
    \multirow{4}{*}{Starting model}
      & 1 & 61.3 & 58.4 & 61.7 & 53.4 & 19.6 & 50.9 & 19.7k \\
      & 2 & 87.1 & 89.8 & 70.0 & 69.1 & 31.1 & 69.4 & 13.8k \\
      & 3 & 90.4 & 92.2 & 74.1 & 73.5 & 31.9 & 72.5 & 12.1k \\
      & 4 & 93.8 & 94.2 & 73.5 & 74.0 & 34.7 & 74.0 & 11.7k \\
    \midrule
    \multirow{4}{*}{Single rung}
      & 1 & 74.6 & 71.5 & 65.1 & 56.2 & 19.8 & 57.4 & 22.5k \\
      & 2 & 90.0 & 92.6 & 72.2 & 70.2 & 31.3 & 71.3 & 14.6k \\
      & 3 & 97.1 & 94.1 & 74.6 & 74.1 & 34.4 & \textbf{74.8} & 12.8k \\
      & 4 & 93.3 & 96.6 & 74.2 & 75.1 & 35.9 & \textbf{75.0} & 12.4k \\
    \midrule
    \multirow{4}{*}{Static ladder}
      & 1 & 67.1 & 71.5 & 64.1 & 55.3 & 20.2 & 55.6 & 21.1k \\
      & 2 & 91.7 & 91.4 & 71.4 & 70.2 & 30.7 & 71.1 & 13.9k \\
      & 3 & 92.5 & 92.7 & 73.1 & 73.4 & 35.1 & 73.4 & 12.0k \\
      & 4 & 94.6 & 95.0 & 75.6 & 74.2 & 34.9 & 74.9 & 11.6k \\
    \midrule
    \multirow{4}{*}{Dynamic ladder}
      & 1 & 76.7 & 76.9 & 65.7 & 56.1 & 21.2 & \textbf{59.3} & 22.6k \\
      & 2 & 90.8 & 92.8 & 74.2 & 70.1 & 31.9 & \textbf{72.0} & 14.8k \\
      & 3 & 93.3 & 93.1 & 74.4 & 73.8 & 33.7 & 73.7 & 13.1k \\
      & 4 & 90.8 & 95.3 & 75.5 & 75.3 & 35.1 & 74.4 & 12.7k \\
    \bottomrule
  \end{tabular}%
  }
  \caption{Depth-distillation recipes on the five recipe-selection benchmarks. For each recipe, we report the checkpoint with the best average over the four loop counts. Bold marks the best average at each $k$ among the three recipes. Output tokens are averaged per answer. Run-to-run variation of the average is about $\pm0.8$ points.}
  \label{tab:pt_dd_recipes}
\end{table}

Table~\ref{tab:pt_external_teacher} compares the math probe with its $k'=4$ depth teacher against the same probe with Nemotron~3.5 Super as teacher (Section~\ref{sec:post_training_dd_recipes}).

\begin{table}[H]
  \centering
  \small
  \setlength{\tabcolsep}{6pt}
  \renewcommand{\arraystretch}{1.15}
  \begin{tabular}{r|rr|rr}
    \toprule
    & \multicolumn{2}{c|}{\textbf{Nemotron 3.5 Super teacher}} & \multicolumn{2}{c}{\textbf{Depth teacher, $k'=4$}} \\
    \textbf{Step} & \textbf{AIME 2026} & \textbf{Output tokens} & \textbf{AIME 2026} & \textbf{Output tokens} \\
    \midrule
    0 & 61.3 & 23.4k & 61.3 & 23.4k \\
    10 & 11.3 & 228.3k & 64.6 & 28.2k \\
    20 & 25.0 & 210.5k & 67.5 & 26.6k \\
    30 & 25.4 & 180.6k & 72.1 & 27.1k \\
    38 & 30.8 & 165.7k & 68.3 & 28.1k \\
    \bottomrule
  \end{tabular}
  \caption{Math probe at $k=1$ with an external teacher and with the depth teacher, on the same prompts in the same order. AIME 2026 is pass@1 over 8 samples per problem. Output tokens are averaged per AIME 2026 answer, with a generation limit of 245,760 tokens.}
  \label{tab:pt_external_teacher}
\end{table}

\end{document}